\documentclass{article}

\usepackage{amsmath}
\usepackage{amssymb}
\usepackage{fullpage}
\usepackage{hyperref}
\hypersetup{colorlinks,linkcolor={cvprblue},citecolor={cvprblue},urlcolor={RoyalBlue}} 
\usepackage{url}
\usepackage{graphicx}
\usepackage[capitalize]{cleveref}
\usepackage{booktabs}       % professional-quality tables
\usepackage{xcolor}         % colors
\usepackage{float}
\usepackage{colortbl}
\usepackage{enumitem}
\usepackage{multirow}
\usepackage[mathscr]{eucal}
\usepackage[export]{adjustbox}
\usepackage{multicol,lipsum}
\usepackage{arydshln}
\usepackage{pifont}
\usepackage[table, dvipsnames, svgnames]{xcolor}
\usepackage{comment}
\usepackage{wrapfig}
\usepackage{subcaption}
\usepackage{makecell}
\usepackage{pifont}
\usepackage[numbers]{natbib}
\usepackage{marvosym}
\usepackage{algorithm}
\usepackage{algpseudocode}

\def\p{{\bf p}}

\def\x{{\bf x}}

\def\w{{\bf w}}
\def\0{{\bf 0}}
\def\1{{\bf 1}}

\definecolor{cvprblue}{rgb}{0.21,0.49,0.74}
\definecolor{col33}{RGB}{206, 239, 255}
\definecolor{darkgreen}{rgb}{0.3, 0.75, 0.3}
\definecolor{lightred}{rgb}{1.0, 0.5, 0.5}
\definecolor{lightgrey}{rgb}{0.9,0.9,0.9}
\newcommand{\cmark}{{\checkmark}}%
\newcommand{\xmark}{{$\times$}}%
\newcommand{\gain}[1]{\textcolor{Green}{\textsuperscript{+#1}}}
\newcommand{\drop}[1]{\textcolor{Red}{\textsuperscript{-#1}}}

\let\citeoriginal\cite
\renewcommand{\cite}[1]{{\normalsize\citeoriginal{#1}}}

\newcommand{\algorithmicdata}{\textbf{Data:}}
\newcommand{\DATA}{\item[\algorithmicdata]}

\newcommand{\algorithmicparam}{\textbf{Parameters:}}
\newcommand{\PARAM}{\item[\algorithmicparam]}

\title{Few-Shot Visual Species Recognition with \\ Synthesized Species Images}

\author{Hanxin Wang$^{1, }$\thanks{The first two authors make equal contributions. $^\text{\Letter}$Corresponding author.} \quad Tian Liu$^{2, *}$ \quad Shu Kong$^{1, 3, \text{\Letter}}$ \\
$^1$University of Macau \quad $^2$Texas A\&M University \quad $^3$IAIBS \\ 
{\small \em website: \url{https://hannawang09.github.io/projects/boisr/}}
}

\begin{document}

\date{}
\maketitle

\begin{center}
\centering
\begin{minipage}[c]{0.69\textwidth}
\vspace{-4mm}
    \centering
    \scriptsize  \vspace{4mm} reference \hspace{1mm} TaxaDiff  \hspace{2mm} BOB \hspace{3mm} T2I syn. \hspace{1mm} I2I syn. \hspace{5mm} vanilla \hspace{10mm} \textbf{BOISR} \hspace{1mm} \ \\
    \vspace{-0.5mm}
    \includegraphics[width=\linewidth]{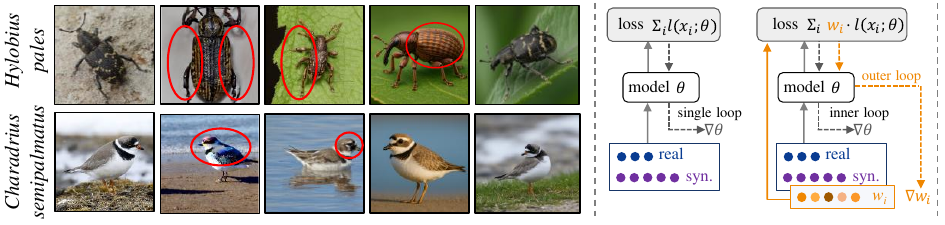}
\end{minipage}
\begin{minipage}[c]{0.29\textwidth}
    \centering
    \includegraphics[width=\linewidth]{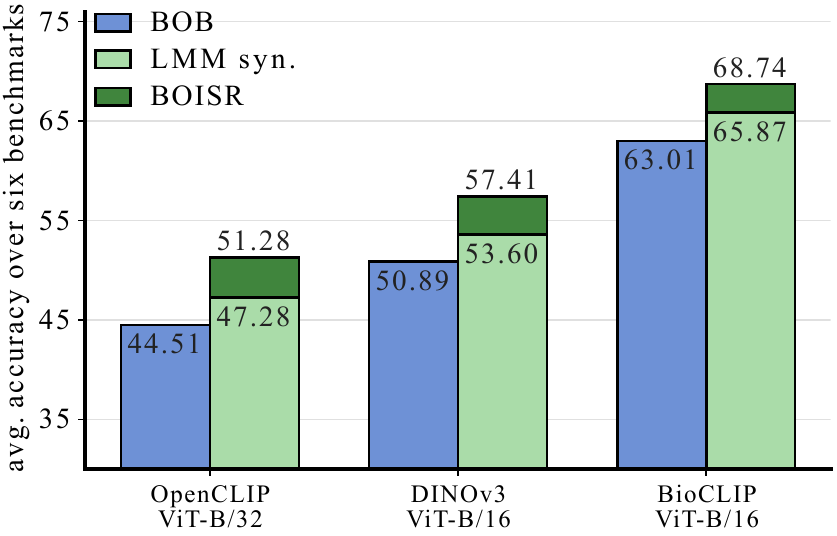}
\end{minipage}    
\captionsetup{hypcap=false}
\vspace{-3mm}
\captionof{figure}{\small
    \textbf{Overview of this study for few-shot visual species recognition (VSR).}
    \textbf{Left:}
    A strategy to mitigate data scarcity is synthetic data augmentation (SDA),
    e.g., TaxaDiffusion \cite{monsefi2025taxadiffusion} and BOB \cite{yang2026beyond} develop sophisticated image generation models to synthesize species images for facilitate training VSR models.
    We show that off-the-shelf Large Multimodal Models (LMMs) readily generate species images via text-to-image (T2I) or image-to-image (I2I) generation.
    However, synthesized images often contain morphological artifacts.
    \textbf{Middle:}
    To differentiate beneficial from detrimental synthesized images,
    we propose \textit{Bi-level Optimization with Image Synthesis and Reweighting} (\textbf{BOISR}),
    which dynamically learns per-instance weights alongside model parameter updates (Fig.~\ref{fig:BiOISR}), contrasting the standard (single-loop) training that only updates model parameters.
    \textbf{Right:}
    As shown by the summarized results over six challenging benchmarks across different backbones (Tables~\ref{tab:benchmarking_results}-\ref{tab:different_FMs}),
    BOISR significantly outperforms the most recent SDA method BOB.
    }
\captionsetup{hypcap=true}
\label{fig:overview}
\end{center}

\vspace{6mm}
\begin{abstract}
Few-shot visual species recognition (VSR) suffers from a scarcity of training data, 
driven by the niche expertise required for annotation and the lack of imagery for underrepresented species.
To address this data scarcity issue,
we explore synthetic data augmentation (SDA) that uses off-the-shelf Large Multimodal Models (LMMs) to synthesize training images.
Contrasting to existing SDA methods, 
which develop sophisticated models for species image generation, 
LMMs readily produce abundant high-quality images via either text-to-image or image-to-image generation.
However, synthesized images often exhibit morphological artifacts that degrade model training.
To automatically differentiate beneficial from detrimental synthetic samples during training,
we propose \textbf{B}i-level \textbf{O}ptimization with \textbf{I}mage \textbf{S}ynthesis and \textbf{R}eweighting (\textbf{BOISR}) that jointly optimizes model parameters and learns per-instance weights.
The weights are applied to individual training examples and learned based on their contributed performance gains on the few-shot labeled images.
That said, BOISR uses the few-shot images for both training and validation,
resolving the data-exhaustion dilemma known in few-shot learning.
Extensive experiments show that BOISR significantly outperforms prior works, 
e.g., +5\% accuracy gains over the most recent SDA method across 
six challenging VSR benchmarks.
\vspace{15mm}
\end{abstract}

\section{Introduction}

Visual Species Recognition (VSR) aims to identify flora and fauna at species level from images.
VSR is crucial to accelerating scientific discovery across the life sciences, such as evolutionary biology~\cite{mayr1970populations, romero2020improving, adaime2026deep}, 
ecology~\cite{borowiec2022deep}, palynology~\cite{germeraad1968palynology, Adaime2025pollen, feng2025addressing}, systematics~\cite{mayr1999systematics, he2024opportunities}, 
and phylogenetics~\cite{nixon1990amplification, barraclough2001phylogenetics, zuntini2024phylogenomics, adaime2024deep}. 
However, automating VSR via machine learning is severely hindered by data scarcity: species-level annotation is prohibitively expensive, requires rare domain expertise \cite{hopkins2002declines}, and remains largely infeasible for underrepresented taxa~\cite{su2021realistic, parashar2024neglected, liu2025visual}.
Consequently, formulating VSR as few-shot learning (FSL) is more practical, where models learn from only a few expert-labeled images per species.

To address data scarcity in downstream tasks,
recent FSL  work \cite{liu2025few, wang2025robust} retrieves task-relevant open-source data as augmented training data, alongside Vision Foundation Model (VFM) finetuning.
However, for highly specialized tasks like VSR,
real species-specific images are too scarce for effective retrieval,
making synthetic data augmentation (SDA) a compelling alternative.
While prevailing image synthesis studies focus on general concepts~\cite{he2022synthetic, da2023diversified, kim2024datadream, wang2024enhance},
TaxaDiffusion \cite{monsefi2025taxadiffusion} explores species-level image generation, though its utility for downstream VSR remains unexplored.
More recently,  BOB \cite{yang2026beyond} finetunes Stable Diffusion for fine-grained and species image generation.
Yet, training on its synthesized images degrades performance compared to the few-shot finetuning (FSFT) baseline \cite{liu2025few} (\Cref{tab:benchmarking_results}).
Crucially, prior studies have overlooked Large Multimodal Models (LMMs) for species image synthesis.
We bridge this gap by showing that LMM-synthesized species images significantly outperform BOB's when finetuning VFMs for VSR (Fig.~\ref{fig:overview}).

Synthesizing species images is challenging and fine-grained morphological details are critical. 
Consequently, synthesized images often exhibit morphological artifacts (\cref{fig:overview}-left), which can degrade VSR model training.
Distinguishing beneficial from detrimental synthesized images is therefore essential to maximizing training efficacy.
To this end,
we first explore a baseline strategy that assigns per-instance weights based on feature similarity between each synthetic image and the few-shot labeled examples of the same species. 
Using similarity as a proxy for sample importance yields notable improvements in VSR performance.
Yet,
similarity alone does not fully reflect a sample's actual utility during model training.
To overcome this limitation, we propose a bi-level optimization approach that dynamically learns per-instance weights jointly with model parameter updates.
Our final method, termed \textbf{B}i-level \textbf{O}ptimization with \textbf{I}mage \textbf{S}ynthesis and \textbf{R}eweighting (\textbf{BOISR}),
significantly outperforms both existing FSL and SDA methods across six benchmarks (\Cref{tab:benchmarking_results}).

We summarize our three key contributions below:
\begin{enumerate}[leftmargin=15pt, topsep=0pt, itemsep=5pt,parsep=-2pt]
    \item 
    We show that modern LMMs can synthesize high-quality species-specific images that serve as effective training data for VSR, outperforming prior SDA approaches.

    \item
    To mitigate the impact of morphological artifacts in synthesized images, we introduce the bi-level optimization framework BOISR that dynamically learns per-instance sample weights jointly with model parameter updates.
    
    \item
    Extensive experiments across six VSR benchmarks and multiple VFM backbones show that BOISR consistently outperforms existing FSL and SDA methods, establishing new state-of-the-art performance.
\end{enumerate}

\section{Related Works}
\label{sec:related-works}

{\bf Visual Species Recognition (VSR)} is crucial to life sciences,
such as evolutionary biology~\cite{mayr1970populations, kong2016spatially}, ecology~\cite{schluter2001ecology}, palynology~\cite{germeraad1968palynology, punyasena2022automated}, systematics~\cite{mayr1999systematics}, and phylogenetics~\cite{nixon1990amplification}. 
Automating VSR via machine learning typically requires massive annotated training images~\cite{duan2012discovering, zhang2014part, lin2015bilinear, kong2017low}.
However,  species-level annotation requires domain expertise,
making it costly and difficult to scale.
Furthermore, many rare species are insufficiently captured in imagery~\cite{su2021realistic, parashar2024neglected}, 
leaving rather limited images to annotate.
The data scarcity motivates the few-shot setup for VSR \cite{madan2024revisiting, liu2025few, picek2025fungitastic}, 
where only a few exemplar images, alongside species descriptions, are provided. 
Existing methods adapt Vision-Language Models (VLMs) or Vision Foundation Models (VFMs) to the few-shot labeled images,
exploiting the generalizable, transferable pretrained features.
In the meantime, recent studies tackle VSR by pretraining biological foundation models (FMs) on billions of bio-images sourced from existing datasets \cite{stevens2024bioclip, gu2025bioclip2, zhang2026biocapexploitingsyntheticcaptions, sastry2024taxabindunifiedembeddingspace}. 
These bio-images were annotated by domain experts and citizen scientists, reflecting a significant prior annotation effort.
Different from the above works,
we focus on species-specific image generation to augment the few-shot labeled data and effective learning algorithm for enhancing VSR performance.

{\bf Synthetic Data Augmentation (SDA).} 
To augment limited training data,
recent FSL methods either exploit task-specific unlabeled data \cite{semi-aves, su2021realistic, liu2026solving} or retrieve task-relevant external data \cite{liu2025few}.
However, these methods fall short in the highly-specialized VSR task,
as many rare species are insufficiently observed in imagery \cite{picek2025fungitastic, parashar2024neglected}.
The extreme data scarcity motivates image synthesis for data augmentation \cite{kong2021opengan}.
Recent advances in text-to-image (T2I) generative models~\cite{rombach2022high, saharia2022photorealistic, nichol2021glide, ramesh2022hierarchical} have substantially improved image quality and controllability, enabling SDA across diverse vision tasks~\cite{zhao2025pseudo, wu2025synthetic, qiu2024aligndiff, loiseau2024reliability}.
In FSL, some methods guide T2I generation by conditioning pretrained image generation models on few-shot examples (added noise)~\cite{he2022synthetic, da2023diversified} or finetuning such models on few-shot data before synthesis~\cite{kim2024datadream, wang2024enhance, monsefi2025taxadiffusion, yang2026beyond}. 
These methods require costly retraining or domain-specific adaptation of generative models and have not exploited off-the-shelf Large Multimodal Models (LMMs) for synthesizing species-specific images.
We bridge this gap by rigorously studying LMMs via both T2I and image-to-image (I2I) generation.
Notably,
synthesized images often exhibit morphological artifacts which can degrade downstream training.
However, existing works have not studied how to improve training over such images of varied quality.
We develop a novel, effective learning algorithm with bi-level optimization that dynamically learns per-instance weights for the synthesized images.

{\bf Data Reweighting} facilitates training by assigning 
per-instance weights to examples during loss computation.
It has been widely studied in long-tailed or imbalanced learning \cite{lin2017focal, tan2020equalization, li2022equalized, alshammari2022long}, 
label noise \cite{ren2018learning}, 
and domain adaptation \cite{cao2018partialeccv, cao2018partialcvpr, zhang2018importance, zhu2024versatile}.
We adopt this idea to improve training on synthesized images of varying quality.
Common reweighting methods derive weights based on data distribution \cite{cui2019classbalancedloss, cao2019learning, chen2019deep},
model confidence \cite{lin2017focal}, and Bayesian uncertainty \cite{khan2019striking}.
Some methods \cite{shu2019meta, ren2018learning} use meta learning
to learn the weights,
but they rely on a validation set of massive, clean data. 
Such a validation set is realistically unavailable in the FSL setting \cite{liu2025few, clap24, liu2026solving}.
Some other methods like IWAN \cite{zhang2018importance} 
adversarially train a domain discriminator and use the discriminator's confidence scores as per-instance weights.
However, confidence scores do not necessarily capture a training sample's utility for improving model training.
To bridge this gap, we propose a novel bi-level optimization approach that (1) repurposes few-shot training data as validation data,
and
(2) dynamically learns per-instance weights for synthesized images based on
their contribution to validation performance gains.
Our approach significantly outperforms prior methods for VSR.

\section{Methodology}
\label{sec:methods}

Our methodological contributions consist of LMM-based species image synthesis and comprehensive evaluations (\S\ref{ssec:methods_synthesis}),
and a novel bi-level optimization approach to model training and per-instance weight learning (\S\ref{ssec:methods_learning}).

\subsection{Methods of Species Image Generation}
\label{ssec:methods_synthesis}

We explore LMMs to synthesize species images via both text-to-image (T2I) and image-to-image (I2I) generation. 
We compare our methods with the strong FSL method Few-Shot Fine-Tuning (FSFT) \cite{liu2025few} and the most recent SDA method BOB \cite{yang2026beyond}.
For reproducible and efficient analysis, 
we use the open-source LMMs Qwen-Image~\cite{wu2025qwen} and Qwen-Image-Edit-2509~\cite{wu2025qwen} for T2I and I2I generation, respectively.
For each prompting method,
we synthesize four images and
use them along with 4-shot labeled real images to finetune the visual encoder of OpenCLIP ViT-B/32~\cite{cherti2023reproducible}.

\begin{figure*}[t]
\small
  \centering
  \begin{minipage}[c]{0.35\textwidth}
  \includegraphics[width=\linewidth]{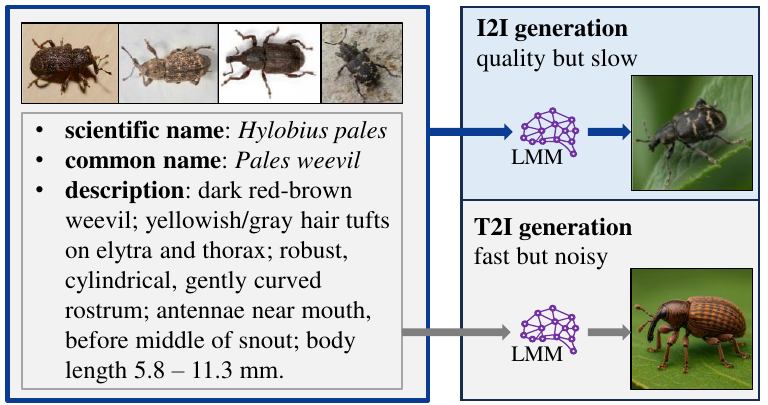}
  \end{minipage}
  \hfill
  \begin{minipage}[c]{0.64\textwidth}
  {
    \setlength{\tabcolsep}{0.43em}
    \scalebox{0.6}{
    \begin{tabular}{ccccclllllll}
    \toprule
    & \multicolumn{2}{c}{text input} & \multicolumn{2}{c}{visual input} &  \multirow{2}[2]{*}{\makecell{Insecta}} & \multirow{2}[2]{*}{\makecell{Weeds}} & \multirow{2}[2]{*}{\makecell{Mollusca}} & \multirow{2}[2]{*}{\makecell{PlantDoc}} & \multirow{2}[2]{*}{\makecell{Fungi}} 
    & \multirow{2}[2]{*}{\makecell{Aves}} 
    & \multirow{2}[2]{*}{mean}  \\
    \cmidrule(lr){2-3} \cmidrule(lr){4-5}
    & \makecell{name} & 
    \makecell{desc.} & 
    \makecell{single} & 
    \makecell{4-shot} & & & & & & & \\
    \midrule
    \rowcolor{lightgrey} & \multicolumn{4}{l}{BOB \cite{yang2026beyond}} & 51.99 & 70.76 & 58.81 & 33.95 & 15.22 & 36.30 &   44.51 \\
    
    \rowcolor{lightgrey} & \multicolumn{4}{l}{FSFT \cite{liu2025few}} & 43.20 & 69.77 & 55.82 & 42.59 & 13.93 & 47.23 & 45.42 \\
    \midrule
    \multirow{2}{*}{\rotatebox{90}{T2I}} & \cmark &        &        &        & 40.45 \drop{2.75}          & 66.27 \drop{3.50} & 51.14 \drop{4.68} & 42.44 \drop{0.15} & 13.33 \drop{0.60} & 49.45 \gain{2.22} & 43.85 \drop{1.57} \\
    & \cmark & \cmark &        &        & 41.55 \drop{1.65}          & 69.11 \drop{0.66} & 55.97 \gain{0.15} & 44.91 \gain{2.32} & 15.72 \gain{1.79} & 50.88 \gain{3.65} & 46.36 \gain{0.94} \\
    \midrule
    \multirow{6}{*}{\rotatebox{90}{I2I}} &       &        & \cmark &        & 47.94 \gain{4.74} & 72.40 \gain{2.63} & 54.97 \drop{0.85} & 44.75 \gain{2.16} & 15.80 \gain{1.87} & 48.38 \gain{1.15} & 47.37 \gain{1.95} \\
    & \cmark &        & \cmark &        & 47.84 \gain{4.60}          & 71.96 \gain{2.19} & 55.26 \drop{0.56} & 43.21 \gain{0.62} & 15.53 \gain{1.60} & 48.60 \gain{1.37} & 47.07 \gain{1.65} \\
    & \cmark & \cmark & \cmark &        & 47.53 \gain{4.33}          & 71.41 \gain{1.64} & 55.68 \drop{0.14} & 43.83 \gain{1.24} & 15.40 \gain{1.47} & 48.15 \gain{0.92} & 47.00 \gain{1.58} \\
    &       &        &        & \cmark & 47.32 \gain{4.12}          & 72.84 \gain{3.07} & 56.82 \gain{1.00} & 45.06 \gain{2.47} & 15.82 \gain{1.89} & 48.95 \gain{1.72} & 47.80 \gain{2.38} \\
    & \cmark &        &        & \cmark & 47.12 \gain{3.92}          & 73.17 \gain{3.40} & 56.11 \gain{0.29} & 45.68 \gain{3.09} & 15.74 \gain{1.81} & 48.43 \gain{1.20}  & 47.71 \gain{2.29}  \\
    & \cmark & \cmark &        & \cmark & 47.32 \gain{4.12}          & 74.04 \gain{4.27} & 57.10 \gain{1.28} & 44.44 \gain{1.85} & 15.98 \gain{2.05} & 48.05 \gain{0.82} & 47.82 \gain{2.40}  \\
    \bottomrule
    \end{tabular}}}
  \end{minipage}
  \vspace{-3mm}
  \caption{\small
  \textbf{Images synthesized by off-the-shelf LMMs readily facilitate training.}
  \textbf{Left:} We evaluate both text-to-image (T2I) and image-to-image (I2I) generation, 
  using Qwen-Image~\cite{wu2025qwen} and  Qwen-Image-Edit-2509~\cite{wu2025qwen}, respectively, on six benchmarks (detail in \S\ref{label:exp}).
  It is worth noting that T2I is much faster than I2I, while the latter synthesizes higher-quality images.  
  \textbf{Right:}
  We compare different prompts with or without species names, morphological trait descriptions,
  single or all few-shot labeled images.
  In each setting,
  we generate four images, use them to augment 4-shot training examples for fully finetuning the visual encoder of OpenCLIP ViT-B/32~\cite{cherti2023reproducible}.
  Training with synthesized images via T2I (ref. ``text input'') barely outperforms the FSFT baseline \cite{liu2025few},
  whereas I2I generates images that remarkably help training (ref. ``visual input'').  
  Moreover, training with I2I-synthesis remarkably outperforms the prior method BOB \cite{yang2026beyond}, which synthesizes 100 images in this table.
  This demonstrates that LMMs readily synthesize higher-quality species images to facilitate VSR model training.
  Subscripts denote the accuracy gains over the FSFT method.
  }
  \label{fig:ablation_synthesis}
\end{figure*}

\textbf{Text-to-Image (T2I) Synthesis.}
The prompts include both the scientific and common names of the target species, 
optionally along with the description of its morphological traits (Fig.~\ref{fig:ablation_synthesis}-left).
Supplement \S\ref{sec:prompts} provides an exemplar T2I prompt.
\cref{fig:ablation_synthesis}-right shows that T2I synthesis  with only species names underperforms BOB \cite{yang2026beyond}, and the FSFT \cite{liu2025few} that does not exploit synthesized images;
yet,
adding morphological trait descriptions improves synthesis quality, improving model training to outperform BOB and FSFT.
Nevertheless,
training with T2I synthesis does not consistently improve across benchmarks,
implying that prompting using texts alone may be insufficient for synthesizing high-quality images to facilitate training.
This motivates our next study, including the few-shot labeled images in prompts.

\begin{wrapfigure}{r}{0.55\textwidth}
    \centering
    \vspace{0mm}
    \includegraphics[width=\linewidth]{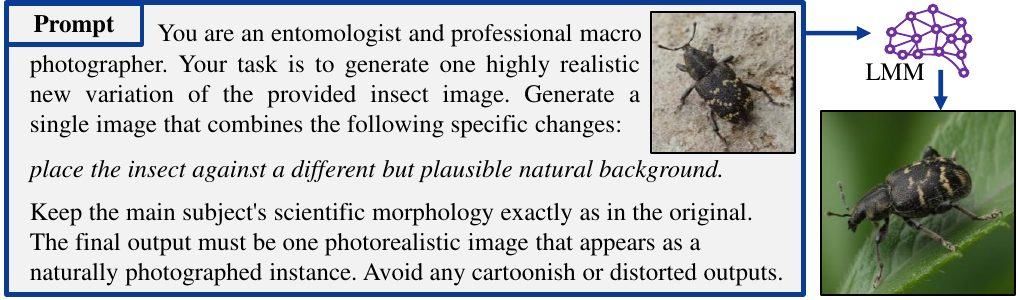}
    \vspace{-7mm}
    \caption{\small
    Prompts for I2I generation incorporate both morphological trait descriptions and one or more few-shot labeled images for the target species.
    While image diversity is desirable, high-quality results are best achieved when prompting LMMs to vary the background rather than the foreground target.
    }
    \label{fig:prompt_I2I}
    \vspace{-4mm}
\end{wrapfigure}

\textbf{Image-to-Image (I2I) Synthesis}
extends T2I by including one or more (few-shot) labeled real images to the prompt (Fig.~\ref{fig:prompt_I2I}).
As shown in Fig.~\ref{fig:ablation_synthesis}-right,
adding an image to prompt achieves remarkable accuracy gain over the T2I counterparts, BOB, and FSFT;
prompting with all the few-shot labeled images improves the final accuracy slightly further.
However,
in I2I synthesis,
additionally including morphological trait descriptions yields no performance gains.
That said, 
by referring to the images in the prompt, LMMs produce higher-quality species images, even when they do not know the species solely from textual descriptions.

\textbf{Remarks.}
Incorporating images into prompts increases token consumption, making I2I slower than T2I generation: 55s vs. 37s per synthesized species image.
On the other hand, these visual references guide LMMs to produce higher-quality outputs than T2I alone.
However,
even with varying random seeds across prompts, visual diversity  is primarily from varied backgrounds rather than diverse foreground species.
Moreover,
when scaling up data by combining T2I- and I2I-synthesized images,
different mixtures yield inconsistent gains or degradations across benchmark (\Cref{tab:data_mix}).
Presumably, each generation paradigm introduces systematic morphological artifacts for certain species.
As such artifacts are difficult to detect and filter manually (\cref{fig:overview}-left),
we develop a principled training algorithm to maximize the utility of the combined synthetic pool.

{
\setlength{\tabcolsep}{0.4em}
\begin{table}[t]
  \centering
\begin{minipage}{0.48\textwidth}
    \scalebox{0.7}{
    \begin{tabular}{lcccccc}
    \toprule
    data source & Insecta & Weeds & Mollusca & PlantDoc & Fungi & Aves \\
    \midrule
    
    \rowcolor{lightgrey} FSFT \cite{liu2025few} & 43.20 & 69.77 & \textbf{55.82} & 42.59 & 13.93 & 47.23  \\

    \midrule
    T2I (8) & 35.74 & 66.16 & 52.56 & \textbf{44.60} & 14.93 & \textbf{50.25} \\
    
    I2I (24) & \textbf{50.34} & \textbf{73.82} & 55.40 & \underline{44.14} & \underline{16.85} & 48.03 \\
    
    T2I+I2I (32) & \underline{48.11} & \underline{73.71} & \underline{55.54} & 43.84 & \textbf{17.14} & \underline{49.78} \\
    \bottomrule
    \end{tabular}}
\end{minipage}
  \hfill
\begin{minipage}{0.51\textwidth}
    \caption{\small
      For each benchmark,
      we train three models on three synthetic data sources (cf. Fig.~\ref{fig:ablation_synthesis}), plus 4-shot real training images.
      These models exhibit varying performance gains across benchmarks compared with FSFT.
      This implies that no single synthesis strategy works universally across datasets.
      As dataset-specific generation is non-trivial,
      we propose dynamically learning per-instance weights jointly with model parameter updates to maximize training efficacy across the entire pool of synthesized images.
      }
  \label{tab:data_mix}
\end{minipage}
\end{table}
}

{
\setlength{\tabcolsep}{0.4em}
\begin{table}[t]
\vspace{-5mm}
  \centering
  \begin{minipage}{0.48\textwidth}
    \scalebox{0.58}{
    \begin{tabular}{llclll}
    \toprule
    & methods & w/ syn. & Insecta & Weeds & Mollusca \\
    \midrule
    & \cellcolor{lightgrey}FSFT~\cite{liu2025few}  & \cellcolor{lightgrey}\xmark & \cellcolor{lightgrey}43.20 & \cellcolor{lightgrey}69.77 & \cellcolor{lightgrey}55.82 \\
    & \cellcolor{lightgrey}BOB \cite{yang2026beyond} & \cellcolor{lightgrey}\cmark &  \cellcolor{lightgrey}51.99 & \cellcolor{lightgrey}70.76 & \cellcolor{lightgrey}58.81  \\
    \midrule
    \multirow{5}{*}{\rotatebox{90}{\textbf{BOISR}}}& vanilla / finetuning & \cmark & 50.00\gain{6.80} & 73.82\gain{4.05} & 57.39\gain{1.57} \\
    & \quad + filtering  & \cmark & 49.69\gain{6.49} & 74.81\gain{5.04} & 57.81\gain{1.99} \\
    
    & \quad + similarity-based reweighting & \cmark & 52.13\gain{8.93} & 74.92\gain{5.15} & 58.95\gain{3.13} \\
  
    & \quad \quad + calibration learning & \cmark & 53.75\gain{10.55} & 75.14\gain{5.37} & 59.66\gain{3.84} \\
    
    &  \quad \quad \quad + instance-weight learning & \cmark & 54.40\gain{11.20} & 76.56\gain{6.79} & 62.78\gain{6.96} \\
    \bottomrule
    \end{tabular}}
  \end{minipage}
  \hfill
  \begin{minipage}{0.51\textwidth}
    \vspace{3mm}
      \caption{\small
      {\bf Results of progressively developed methods for per-instance weight learning.}
      All the methods finetune the visual encoder of OpenCLIP ViT-B/32~\cite{ilharco2021openclip},
      on 4-shot real images and LMM-generated 80 images per species.
      Results are reported on the Insecta dataset.
      Refer to \S\ref{ssec:methods_synthesis} for synthesis details.
      }
  \label{tab:ablation_finetuning}
  \end{minipage}
\end{table}}

\subsection{Training with Per-Instance Weights}
\label{ssec:methods_learning}

To effectively train on synthesized images of varying quality, 
we begin by establishing a vanilla finetuning baseline and then progressively introduce  adaptive strategies (\Cref{tab:ablation_finetuning}).
We denote the real and synthetic training sets
as $\mathcal{D}^r=\{(\x_i^r,y_i^r)\}_{i=1}^{N_r}$ and $\mathcal{D}^s=\{(\x_i^s,y_i^s)\}_{i=1}^{N_s}$, respectively, 
where $\x_i$ and $y_i$ denote an image and its species label.

\textbf{Vanilla Finetuning as a baseline.}
Following the recent few-shot recognition method~\cite{liu2025few},
we finetune a pretrained visual encoder $V(\cdot)$ on $\mathcal{D}^r$ and $\mathcal{D}^s$ using cross-entropy (CE) loss $\mathcal{L}_{CE}$:
\begin{equation}
\small
\mathcal{L}_{\mathrm{CE}}
=
\sum_{i=1}^{N_r}\ell(\x_i^r,y_i^r; \theta)
+
\sum_{i=1}^{N_s}\ell(\x_i^s,y_i^s; \theta),
\label{Eq: CE-Loss}
\end{equation}
where
$\ell(\x,y; \theta) = 
    -\log 
    \frac{\exp(\w_{y}^T  \cdot V(\x))}{\sum_{j=1}^K \exp(\w_{j}^T \cdot V(\x))}$,
and $\theta$ denotes model parameters including all the $K$ species' classifier weights: $\w_j$ for species-$j$.

\textbf{Filtering}
is a common strategy for mitigating noise in synthetic training data~\cite{da2023diversified, he2022synthetic}. 
We use feature similarity between a synthetic image and the few-shot labeled real images to determine whether to drop this synthetic image.
Specifically,
we use the FSFT model \cite{liu2025few} to extract features for both synthetic and real images.
We compute per-species prototype as the mean feature over few-shot labeled real images,
denoted as $\p_{j}$ for species-$j$.
Then, we compute the cosine similarity $s_i = \operatorname{cos}(\x_i^s, \p_{y_i^s})$. 
We remove the synthetic images whose $s_i< 0.5$ and train models over remaining images using the CE loss in Eq.~\ref{Eq: CE-Loss}.
\Cref{tab:ablation_finetuning} shows that filtering yields inconsistent improvements over the vanilla baseline,
presumably due to the arbitrary threshold 0.5 and a significant removal of synthetic training images.

\textbf{Similarity-Based Reweighting.}
Instead of discarding potentially noisy synthetic images in training,
we use all synthetic samples but apply per-instance weights $w_i = \max(0, s_i)$ to the training loss.
Meanwhile,
as few-shot labeled images (by domain experts) are representatives of target species,
we set their weights as 1.
We train models using weighted CE loss below:
\begin{equation}
\small
\mathcal{L} 
=
\sum_{i=1}^{N_r}\ell(\x_i^r,y_i^r; \theta)
+
\sum_{i=1}^{N_s}w_i\ell(\x_i^s,y_i^s; \theta),
\label{Eq: weighted_loss}
\end{equation}
\Cref{tab:ablation_finetuning} shows that this simple reweighting method 
outperforms both the vanilla and filtering approaches.
It also outperforms FSFT \cite{liu2025few} and BOB \cite{yang2026beyond}.
Despite promising results,
similarity alone does not fully reflect a sample's actual utility during model training,
motivating us to learn calibration parameters for reducing the training loss, present next.

\begin{figure}[t]
\small
  \centering
  \begin{minipage}{0.42\textwidth}
    \includegraphics[width=\linewidth]{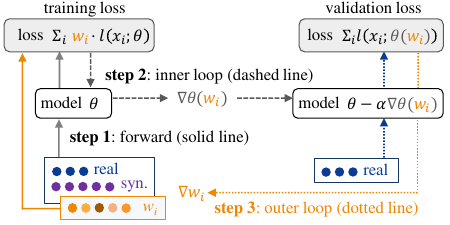}
  \end{minipage}
  \hfill
  \begin{minipage}{0.56\textwidth}
      % \vspace{-7mm}
      \caption{\small
      \textbf{Learning per-instance weights via bi-level optimization.}
      When training over both few-shot labeled real images and synthesized images (\S\ref{ssec:methods_synthesis}),
      we assign a learnable per-instance weight $w_i$ to each synthesized image and keep weights for real images as 1. 
      The bi-level optimization proceeds in three steps:
      (1) a forward pass computes the training loss on weighted examples;
      (2) an inner loop computes the gradient w.r.t model parameters $\theta$,
      where the gradient $\nabla \theta(w_i)$ is a function of per-instance weights;
      and (3) an outer loop backpropagates the validation loss computed only on the few-shot labeled real images and computes gradient of per-instance weights.
      Learning per-instance weights automatically differentiates beneficial and detrimental synthesized images.
      }
  \label{fig:BiOISR}
  \end{minipage}
  % \vspace{-3mm}
\end{figure}

\textbf{Learning to Calibrate Similarity-Based Weights.}
We leverage sample similarity scores $s_i$ as a prior for per-instance weight learning. 
Specifically, 
we introduce two parameters, a bias term $\beta$ and a temperature $t$, to calibrate the similarity score of each synthetic training image: $w_i = \sigma\left(\frac{s_i-\beta}{t}\right)$,
where $\sigma(\cdot)$ is the sigmoid function. 
We initialize $\beta$ as the mean similarity score over all synthetic images and set $t=0.07$.
Both parameters are jointly updated with the model parameters by minimizing the weighted objective in Eq.~\ref{Eq: weighted_loss}.
Note that direct minimization theoretically permits a trivial collapse where 
$\beta \rightarrow \infty$, drives all weights $w_i \rightarrow 0$.
We empirically prevent this using a small learning rate with a decay schedule.
As shown in \Cref{tab:ablation_finetuning},
learning this global calibration over similarity scores notably improves performance.
Nevertheless,
globally calibrated weights remain strictly monotonic w.r.t visual similarity:
if an outlier synthetic image is visually similar yet harmful to optimization,
it will still receive a higher weight than most beneficial examples.
This limitation motivates a new weighting mechanism that directly accounts for the actual performance gains induced by each individual training example,
which we develop next.

\textbf{Bi-level Optimizing Model Parameters via Reweighting.}
Building on the previous calibrated similarity-based weights,
we learn per-instance multiplier $\exp(\delta_i)$:
\begin{equation} \small
    w_i = \exp(\delta_i) \cdot \sigma\left(\frac{s_i - \beta}{t}\right).
\label{eq: final_weight} 
\end{equation}
Following \cite{ren2018learning},
we initialize $\delta_i= 0$ and learn it at each iteration of model training.
Notably,
we apply an exponential operator, $\exp(\delta_i)$, to (1) guarantee a non-negative multiplier,
and (2) ensure that updates begin at 1 (i.e., preserving the similarity-based prior).
We jointly learn $\delta_i$, alongside model updates, as illustrated in~\cref{fig:BiOISR}.
Conceptually,
learning the per-instance weights has three key steps:
(1) an inner loop computes training loss (Eq.~\ref{Eq: weighted_loss});
(2) the model parameters are temporarily updated toward a meta-model formulated as a function of the per-instance weights;
(3) an outer loop evaluates a validation loss using this meta-model and backpropogates the loss to update the weights $w_i$.
Using updated weights $w_i$,
a subsequent loop on the training batch updates model parameters $\theta$ independent of the meta-model.
\Cref{alg:meta_reweighting} outlines the pseudocode of our bi-level optimization framework,
which can be efficiently implemented using modern deep learning libraries that support auto-differentiation.
We provide executable code in the supplementary material.
\Cref{tab:ablation_finetuning} shows that learning per-instance weights remarkably improves over the previously explored methods.

\begin{algorithm}[t]
\small
\caption{Bi-level Optimization of Model Parameters via  Learning Per-Instance Weights}
\label{alg:meta_reweighting}
\begin{algorithmic}[1]
\DATA few-shot images in $\mathcal{D}_r$,
synthetic images in $\mathcal{D}_s$

\PARAM initialized model parameters $\theta$, 
learnable calibration parameters $\beta$ and $t$

\Require 
% and their pre-computed similarity scores $\{s_i\}_{i=1}^{\vert\mathcal{D}_s\vert}$,
learning rates $\alpha$ and $\eta$,
batch sizes for real and synthetic training images $n_r$ and $n_s$,
validation batch size $m$

% \State Initialize model parameters $\theta$ and 
\For{$k=0 \dots T-1$}
    \State $\{(\x^r_i,y^r_i)\}_{i=1}^{n_r}\leftarrow
    \operatorname{SampleMiniBatch}(\mathcal{D}_r,n_r)$
    
    \State $\{(\x^s_i,y^s_i)\}_{i=1}^{n_s}\leftarrow
    \operatorname{SampleMiniBatch}(\mathcal{D}_s,n_s)$
    
    \State $\{(\x^v_i,y^v_i)\}_{i=1}^{m} \leftarrow \operatorname{SampleMiniBatch}(\mathcal{D}_r, m)$
    
    \State initialize $\delta_i=0$ to compute weights $w_i$ \Comment{Eq.~\ref{eq: final_weight}}
    
    \State compute the meta-training loss ${\mathcal{L}}$ with $w_i$
     \Comment{Eq.~\ref{Eq: weighted_loss}}
    
    \State update meta-model parameters
    $\theta'=\theta-\alpha\nabla_\theta{\mathcal{L}}$
    
    \State compute validation loss $\mathcal{L}_{v} =
    \sum_i %{i\in X_v}
    \ell(\x_i^v, y_i^v; \theta')$

    \State update $\delta_i=-\eta\frac{\partial\mathcal{L}_v/\partial\delta_i}{\sqrt{\sum_{j=1}^{n_s}(\partial\mathcal{L}_v/\partial\delta_j)^2}}$
    
    \State update weights $w_i$ using $\delta_i$ \Comment{Eq.~\ref{eq: final_weight}}

    \State use new weights to compute loss
    $\mathcal{L}$ \Comment{Eq.~\ref{Eq: weighted_loss}}
    
    \State $(\theta,\beta,t)\leftarrow
    \operatorname{OptimizerStep}\big(
    (\mathbf{\theta},\beta,t), \mathcal{L}
    \big)$
\EndFor

\State \Return updated model parameters $\theta$
\end{algorithmic}
% \vspace{-3mm}
\end{algorithm}

\textbf{Remarks.}
Previous studies have explored learning to reweight in a meta-learning fashion, which requires a validation set of massive, clean labeled data \cite{ren2018learning, shu2019meta}.
The recent image synthesis method BOB also requires a validation set to tune hyperparameters \cite{yang2026beyond}.
However, such a validation set is unavailable in the realistic few-shot setting \cite{lin2023multimodality, clap24, liu2025few}.
Consequently,
we repurpose the few-shot training images for validation in the bi-level optimization.
Notably, the recent FSL work \cite{liu2025few} shows that foundation model finetuning presents little overfitting.
This helps explain why our validation strategy using the few-shot labeled training works for the bi-level optimization of VFM parameters and per-instance weights.
Compared with vanilla finetuning,
bi-level optimization theoretically takes $3\times$ training time (\cref{fig:overview}-mid).
We refer the reader to Supplement \S\ref{sec:more_results} for a comprehensive analysis of computational cost in model training, as well as image synthesis by comparing with other methods.

{
\setlength{\tabcolsep}{0.82em}
\begin{table*}[t]
  \centering
  \caption{
  \small
  {\bf Benchmark results} under the 4-shot setting.
  We compare our method with three categories of methods (ZSL, FSL, and SDA).
  All the compared methods run with the visual enccoder of OpenCLIP ViT-B/32~\cite{ilharco2021openclip}.
  Finetuning on the few-shot, and the synthetic images generated by existing methods TaxaDiffusion~\cite{monsefi2025taxadiffusion} and BOB~\cite{yang2026beyond} underperforms few-shot fine-tuning (FSFT), a strong FSL baseline \cite{liu2025few}.
  This demonstrates the challenge of training species image generator from scratch.
  In contrast, 
  with our LMM-generated synthetic images,
  the vanilla finetuning baseline outperforms FSFT by 1.9\%.
  By learning to reweight training images,
  L2R \cite{ren2018learning} readily outperforms the vanilla finetuning baseline;
  our method BOISR, 
  which learns per-instance weights with similarity-based prior,
  yields further remarkable improvements.
  Supplement \S\ref{sec:more_results} provides the results under the 8- and 16-shot settings, where the same conclusion holds, with BOISR achieving gains of 3.09\% and 2.05\% over FSFT, respectively. 
  }
  \vspace{-2mm}
  \scalebox{0.8}{
    \begin{tabular}{c@{\hspace{1.5em}}c@{\hspace{1em}}llrrrrrrr}
    \toprule
          && methods & venue\&year & Insecta & Weeds & Mollusca & PlantDoc & Fungi & Aves  & \cellcolor{col33}mean \\
    \midrule
    \multirow{2}[2]{*}{ZSL} &&  w/ scientific names~\cite{radford2021learning} & \textcolor[rgb]{ .502,  .502,  .502}{ICLR'21} & 4.19  & 41.95  & 14.77  &  22.53     & 1.29  & 8.28  & \cellcolor{col33}15.50 \\
          &&  w/ common names~\cite{parashar2024neglected} & \textcolor[rgb]{ .502,  .502,  .502}{CVPR'24} & 9.97  & 47.21  & 18.32  &   22.69    & 1.29  & 44.45  & \cellcolor{col33}23.96  \\
          
    \midrule
    \multirow{4}[2]{*}{\makecell{FSL}} && Linear probing~\cite{radford2021learning} & \textcolor[rgb]{ .502,  .502,  .502}{ICML'21} & 27.46  & 57.28  & 37.93  & 34.11  & 8.88  & 44.83  & \cellcolor{col33}35.08  \\
          && VPT~\cite{jia2022visual} & \textcolor[rgb]{ .502,  .502,  .502}{ECCV'22} & 42.58  & 66.05  & 53.55  & 40.59  & 12.04  & 43.08  & \cellcolor{col33}42.98  \\
          && LoRA~\cite{hu2022lora}  & \textcolor[rgb]{ .502,  .502,  .502}{ICLR'22} & 42.96  & 66.48  & 55.54  & 40.28  & 10.46  & 42.58  & \cellcolor{col33}43.05  \\
          && FSFT~\cite{liu2025few}  & \textcolor[rgb]{ .502,  .502,  .502}{CVPR'25} & 43.20  & 69.77  & 55.82  & 42.59  & 13.93  & 47.23  & \cellcolor{col33}45.42  \\

    \midrule
    \multirow{7}[4]{*}{\makecell{SDA}} && TaxaDiffusion~\cite{monsefi2025taxadiffusion} & \textcolor[rgb]{ .502,  .502,  .502}{ICCV'25} & 42.41  & 62.98  & 35.65  & 32.25    & 14.74  & 32.58  & \cellcolor{col33}36.77  \\
          && BOB~\cite{yang2026beyond}   & \textcolor[rgb]{ .502,  .502,  .502}{CVPR'26} & 51.99  & 70.76  & 58.81  & 33.95  & 15.22  & 36.30  & \cellcolor{col33}44.51  \\
\cmidrule{2-11}          
    & \multirow{6}{*}{\rotatebox{90}{LMM-synthesis}}
  & vanilla & \textcolor[rgb]{ .502,  .502,  .502}{our baseline} & 50.00  & 73.82  & 57.39  & 42.13  & 16.19  & 44.13  & \cellcolor{col33}47.28  \\    
          
          &       & IWAN~\cite{zhang2018importance}  & \textcolor[rgb]{ .502,  .502,  .502}{CVPR'18} & 47.01 & 70.43 & 58.52 & 40.43 & 14.72 & 36.95 & \cellcolor{col33}44.68 \\
          &       & reweighting via disc.~\cite{zhang2018importance} & \textcolor[rgb]{ .502,  .502,  .502}{CVPR'18} & 51.51 & 73.38 & 56.53 & 44.29 & 17.48 & 43.30 & \cellcolor{col33}47.75 \\

          && SWAT~\cite{liu2025few}  & \textcolor[rgb]{ .502,  .502,  .502}{CVPR'25} & 51.37  & 75.14  & 58.81  & 41.82  & 17.37  & 46.65  & \cellcolor{col33}48.53  \\

          && L2R~\cite{ren2018learning}   & \textcolor[rgb]{ .502,  .502,  .502}{ICML'18} & \underline{52.82}  & \underline{75.36}  & \underline{61.36}  & \textbf{46.76}  & 16.40  & 44.98  & \cellcolor{col33}\underline{49.61}  \\
          
          && \textbf{BOISR} & \textcolor[rgb]{ .502,  .502,  .502}{\bf our final} & \textbf{55.22}  & \textbf{78.20}  & \textbf{62.93}  & \underline{44.75}  & \textbf{18.27}  & \underline{48.28}  & \cellcolor{col33}\textbf{51.28}  \\

    \bottomrule
    \end{tabular}}
  \label{tab:benchmarking_results}
  % \vspace{-1mm}
\end{table*}}

\section{Experiments}
\label{label:exp}

We conduct extensive experiments to validate BOISR by showing its superior performance over existing methods,
and its generalizability to different pretrained VFMs and image synthesis methods.

\subsection{Experiments Setup}
\label{ssec:exp_setup}

\textbf{Benchmarks.}
We use six 
VSR benchmarks sourced from existing species classification datasets.
Specifically, we obtain the ``Aves'' benchmark with 200 bird species from the Aves subset \cite{semi-aves} of iNaturalist 2018 (under CC BY-NC license) \cite{van2018inaturalist}; 
the ``Insecta'', ``Weeds'', and ``Mollusca'' benchmarks from the Species196 dataset \cite{he2023species196} (under CC BY-NC-SA 4.0 license), each covering 78, 20, and 7 species;
the ``Fungi'' benchmark from the FungiTastic-M dataset ~\cite{picek2025fungitastic} (under CC BY 4.0 and CC BY-NC 4.0 licenses), including 196 species.
We further incorporate the PlantDoc dataset \cite{meta-album-2022} (under CC-BY-4.0 license), which consists of 27 classes spanning across 13 plants and 17 diseases. 
For each benchmark, we sample $m$ examples per species ($m = 4, 8, 16$) for training, and use their official held-out test set for evaluation. 
We report results under the 4-shot setting in the main paper and include results for the 8- and 16-shot settings in Supplement \S\ref{sec:more_results}, where conclusions are consistent across these settings. 
We collect the morphological trait descriptions for each species from crowdsourced knowledge platforms; refer to Supplement \S\ref{sec:datasets} for more details.
For quantitative evaluation on each benchmark,
we report top-1 accuracy averaged across all its included species.
Importantly,
we adopt the realistic validation-free protocol \cite{clap24, liu2025few, liu2026solving} to evaluate methods,
i.e., eschewing  a validation set conventionally used for hyperparameter tuning.

\textbf{Models.}
For fair comparison with prior FSL methods, we use the open-source OpenCLIP ViT-B/32 model \cite{cherti2023reproducible} as the primary backbone in benchmark experiments. 
We also use DINOv3 ViT-B/16~\cite{simeoni2025dinov3} and BioCLIP ViT-B/16~\cite{stevens2024bioclip} to evaluate the generalizability of our method across different VFMs (\Cref{tab:different_FMs}).
For synthetic data generation, we use the open-source LMMs Qwen-Image~\cite{wu2025qwen} and Qwen-Image-Edit-2509~\cite{wu2025qwen} for T2I and I2I generation, respectively. 
We show that our method is compatible with other LMMs such as FLUX.2-klein-9B~\cite{flux-2-2025} (\Cref{tab:different_LMMs}).

\begin{figure}[t]
    \centering
    \begin{minipage}{0.48\textwidth}
        \includegraphics[width=0.95\linewidth]{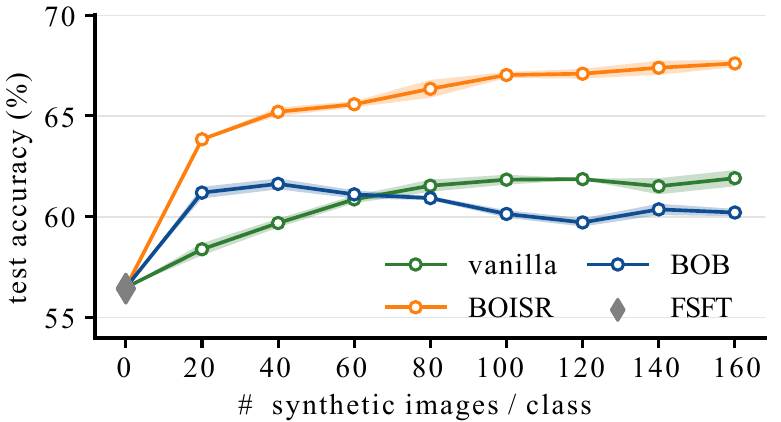}
    \end{minipage}
    \hfill
    \begin{minipage}{0.50\textwidth}
    \caption{
    \small
    {\bf  Synthetic data scale vs. test accuracy} 
    averaged over three random seeds and on the Insecta and Weeds benchmarks, with shade indicating standard deviation. 
    Finetuning the VFM on more BOB-synthesized generated induces overfitting,
    whereas LMM-generated images fosters better training scalability (cf. vanilla).
    With our per-instance weight learning technique,
    BOISR benefits from using more LMM-synthesized images.
     }
    \label{fig:data_scale}
    \end{minipage}
\end{figure}

\textbf{Compared Methods} are from three categories as below: 
\begin{enumerate}[leftmargin=15pt, topsep=0pt, itemsep=5pt,parsep=-2pt]
    \item
    \textbf{Zero-Shot Learning (ZSL)} methods use all candidate species' scientific names~\cite{radford2021learning} or common names~\cite{Parashar2023prompting, parashar2024neglected} to construct prompts,
    and compare their embeddings against test image embeddings via a pretrained VLM  for species recognition.
    
    \item 
    \textbf{Few-Shot Learning (FSL)} methods adapt VLMs using few-shot labeled data, including linear probing \cite{radford2021learning}, visual prompt tuning (VPT) \cite{jia2022visual}, low-rank adaptation (LoRA) \cite{hu2022lora}, and few-shot full finetuning (FSFT) \cite{liu2025few}. 

    \item 
    \textbf{Synthetic Data Augmentation (SDA)}.
    We use an LMM to generate 40 images for I2I and T2I generation, respectively.
    To contrast our novel technique of per-instance weight learning, we term the baseline as ``vanilla'', which fully finetunes a VFM on both real and LMM-synthesized samples, without per-instance weights. 
    TaxaDiffusion \cite{monsefi2025taxadiffusion} and BOB \cite{yang2026beyond} finetunes a Stable Diffusion model using hierarchical taxonomy and contextual descriptions, respectively,
    to synthesize species images. 
    We run each of them to generate 100 synthetic images per species.
    Using their synthesized images, as well as the few-shot labeled images, 
    we finetune the pretrained VFM as their SDA-based species recognition approach. 
    SWAT \cite{liu2025few} originally trains on external real images and few-shot labeled images;
    we run SWAT on the LMM-synthesized images rather than retrieved images.
    The related approach Learning-to-reweight (L2R) \cite{ren2018learning} learns a scalar parameter as a training sample's example's weight, whereas our BOISR learns per-instance weights with a similarity-based prior.
    It originally trains on noisy data;
    we run it the mixed set of few-shot real and LMM-synthesized images.    
    We also modify   IWAN~\cite{zhang2018importance} which originally employs adversarial learning to align feature distributions across domains and uses the adversarial discriminator's confidence scores as instance weights.
    We run it over the real domain (comprising the few-shot real images) and the synthetic domain (comprising LMM-synthesized images).
\end{enumerate}

\textbf{Implementation Details.}
We set hyperparameter setting as those used in prior work \cite{liu2025few, lin2023multimodality, jia2022visual, zanella2024low} (detailed in Supplement \S\ref{sec:hyperparams}). 
For each method, we use its last checkpoint to report test accuracy.
These are rigorous practices adopted in recent literature \cite{liu2025few}.
We use the same set of hyperparameters for all benchmarks.
Following SWAT \cite{liu2025few},
on top of BOISR, we perform the second stage of few-shot finetuning only on the few-shot labeled real images; this brings $\sim$0.6\% accuracy gains over BOISR.
We run all experiments on an NVIDIA A100 GPU (80G).

{
\setlength{\tabcolsep}{0.5em}
\begin{table}[t]
    \begin{minipage}{0.48\textwidth}
        \begin{minipage}{\textwidth}
        \centering
      \caption{
      \small
      {\bf LMMs readily enable synthetic data augmentation (SDA).}
        Training on BOB's synthesized images improves over the few-shot learning method FSFT on some datasets;
        using those synthesized by either Qwen or FLUX.2-klein-9B~\cite{flux-2-2025} helps more.
      }
      \vspace{-3mm}
        \scalebox{0.6}{
        \begin{tabular}{lccccccc}
        \toprule
        methods & Insecta & Weeds & Mollusca & PlantDoc & Fungi & Aves  & \cellcolor{col33}mean \\
        \midrule
        \rowcolor{lightgrey} FSFT~\cite{liu2025few}  & 43.20  & 69.77 & 55.82 & \underline{42.59} & 13.93 & \textbf{47.23} & \cellcolor{col33}45.42 \\
        \midrule
        ft w/ BOB~\cite{yang2026beyond}   & \textbf{51.99} & 70.76 & \textbf{58.81}  & 33.95  & \underline{15.22} & 36.30 & \cellcolor{col33}44.51 \\
        ft w/ Qwen~\cite{wu2025qwen} & \underline{50.00}  & \underline{73.82}  & \underline{57.39}  & 42.13  & \textbf{16.19}  & \underline{44.13}  & \cellcolor{col33}\textbf{47.28} \\
        ft w/ FLUX~\cite{flux-2-2025} & 49.28 & \textbf{73.93} & 54.40 & \textbf{44.29} & 14.51 & 40.63 & \cellcolor{col33}\underline{46.17} \\
        \bottomrule
        \end{tabular}}
        \vspace{3mm}
      \label{tab:different_LMMs}
    \end{minipage}
    \begin{minipage}{\textwidth}
        \centering
      \caption{\small
        {\bf The per-instance weight learning technique in BOISR  works with different synthetic data sources.}
        It consistently yields remarkable performance gains, on all the benchmarks, with synthetic images generated by Qwen, FLUX, and BOB.
       }
      \vspace{-3mm}
        \scalebox{0.61}{
        \begin{tabular}{lccccccl}
        \toprule
        methods  & Insecta & Weeds & Mollusca & PlantDoc & Fungi & Aves & \cellcolor{col33}mean  \\
        \midrule
        w/ Qwen~\cite{wu2025qwen} & 50.00 & 73.82 & 57.39 & 42.13 & 16.19 & 44.13 & \cellcolor{col33}47.28 \\
        \quad + our reweight & 55.22  & 78.20  & 62.93  & 44.75  & 18.27  & 48.28  & \cellcolor{col33}51.28 \\
        \midrule
        w/ FLUX~\cite{flux-2-2025} & 49.28 & 73.93 & 54.40 & 44.29 & 14.51 & 40.63 & \cellcolor{col33}46.17 \\
        \quad + our reweight & 55.05  & 76.78 & 60.94  &   46.30    &   18.13    &   46.80   &  \cellcolor{col33}50.67 \\
        \midrule
        w/ BOB~\cite{yang2026beyond}   & 51.99 & 70.76 & 58.81  & 33.95  & 15.22 & 36.30 & \cellcolor{col33}44.51 \\
        \quad + our reweight  & 56.91 & 75.69 & 63.49 & 41.82 & 19.84  & 46.78 & \cellcolor{col33}50.76 \\
        \bottomrule
        \end{tabular}}
      \label{tab:different_syndata_source}
    \end{minipage}
    \end{minipage}
    \hfill
    \begin{minipage}{0.48\textwidth}
        \centering
        \vspace{0mm}
          \caption{
          \small
          {\bf BOISR generalizes to different backbones.}
          We evaluate BOISR using three VFMs as the backbone to finetune, including OpenCLIP ViT-B/32~\cite{ilharco2021openclip}, DINOv3 ViT-B/16~\cite{simeoni2025dinov3}, and BioCLIP ViT-B/16~\cite{stevens2024bioclip}, a biology-focused foundation model.
          We run in the 4-shot setting for all models.
          BOISR significantly outperforms both FSFT~\cite{liu2025few} and the most recent SDA method BOB~\cite{yang2026beyond} with all backbones.
          }
          \vspace{-2mm}
          \scalebox{0.64}{
            \begin{tabular}{lccccccc}
            \toprule
            methods & Insecta & Weeds & Mollusca & PlantDoc & Fungi & Aves  & \cellcolor{col33}mean \\
            \midrule
            \multicolumn{8}{l}{\cellcolor{lightgrey}OpenCLIP ViT-B/32~\cite{ilharco2021openclip}} \\
            FSFT  & 43.20  & 69.77 & 55.82 & 42.59 & 13.93 & 47.23 & \cellcolor{col33}45.42 \\
            BOB   & 51.99 & 70.76 & 58.81  & 33.95  & 15.22 & 36.30 & \cellcolor{col33}44.51 \\
            vanilla \textcolor[rgb]{ .502,  .502,  .502}{\fontsize{8pt}{11pt}\selectfont ours} & 50.00  & 73.82  & 57.39  & 42.13  & 16.19  & 44.13  & \cellcolor{col33}47.28 \\
            BOISR \textcolor[rgb]{ .502,  .502,  .502}{\fontsize{8pt}{11pt}\selectfont ours} & \textbf{55.22}  & \textbf{78.20}  & \textbf{62.93} & \textbf{44.75}  & \textbf{18.27}  & \textbf{48.28}  & \cellcolor{col33}\textbf{51.28} \\
            \midrule
            \multicolumn{8}{l}{\cellcolor{lightgrey}DINOv3 ViT-B/16~\cite{simeoni2025dinov3}} \\
            FSFT  & 34.23 & 73.93 & 30.26 & 40.59 & 13.96 & 36.48 & \cellcolor{col33}38.24 \\
            BOB & 63.61 & 82.04 & 39.21 & 43.52  & 24.36  & 52.58  & \cellcolor{col33}50.89   \\
            vanilla \textcolor[rgb]{ .502,  .502,  .502}{\fontsize{8pt}{11pt}\selectfont ours} & 65.02 & 82.91 & 35.94 & 49.54 & 27.18 & \textbf{61.00} & \cellcolor{col33}53.60 \\
            BOISR \textcolor[rgb]{ .502,  .502,  .502}{\fontsize{8pt}{11pt}\selectfont ours} & \textbf{68.83} & \textbf{85.00} & \textbf{47.16} & \textbf{54.48} & \textbf{28.54}  & 60.45 & \cellcolor{col33}\textbf{57.41}  
            \\
            \midrule
            \multicolumn{8}{l}{\cellcolor{lightgrey}BioCLIP ViT-B/16~\cite{stevens2024bioclip}} \\
            FSFT  & 75.70  & 94.41 & 67.76 & 48.15 & 27.54 & \textbf{77.63} & \cellcolor{col33}65.20 \\
            BOB &  75.09  & 93.43  & 70.88  & 48.61 & 24.05 & 66.00  & \cellcolor{col33}63.01  \\
            vanilla \textcolor[rgb]{ .502,  .502,  .502}{\fontsize{8pt}{11pt}\selectfont ours} & 76.46 & 93.43 & 70.88 & 52.47 & 28.25 & 73.75 & \cellcolor{col33}65.87 \\
            BOISR \textcolor[rgb]{ .502,  .502,  .502}{\fontsize{8pt}{11pt}\selectfont ours} & \textbf{79.52} & \textbf{94.96}  & \textbf{74.15}  & \textbf{54.78} & \textbf{31.96}  & 77.05   & \cellcolor{col33}\textbf{68.74}  \\
            \bottomrule
            \end{tabular}}
          \label{tab:different_FMs}
    \end{minipage}

\end{table}}

\subsection{Benchmark Results}
\label{ssec:exp_results}

\Cref{tab:benchmarking_results} presents benchmark results.
ZSL methods achieve significantly lower accuracy than others across the six benchmarks, highlighting the challenges of VSR directly using off-the-shelf VLMs. 
Augmenting few-shot data with our LMM-generated synthetic images, namely ``vanilla'', improves over FSFT by +1.8\%, 
whereas training on synthetic images generated by TaxaDiffusion \cite{monsefi2025taxadiffusion} and BOB \cite{yang2026beyond}, two species image generators built ground-up, 
even underperforms FSFT.
This highlights the challenge of training species image generation models from ground-up and the benefit of using off-the-shelf LMMs.

IWAN~\cite{tzeng2017adversarial}, a domain adaptation method,
learns an adversarial discriminator to help mitigate potential real-to-synthetic domain gap and uses the discriminator's confidence scores for instance reweighting.
However, it underperforms the vanilla finetuning baseline.
Built on IWAN,
``reweighting via disc.'' removes the domain alignment component and retains only the discriminator-based reweighting in training. 
Interestingly, it improves performance over the vanilla finetuning baseline.
This result suggests that the synthetic-real domain gap may not be as critical as one might have thought,
while effectively reweighting individual synthetic samples is  more important.

L2R \cite{ren2018learning} learns per-instance weights and yields a notable improvement over the vanilla finetuning.
By exploiting similarity-based prior (Eq.~\ref{eq: final_weight}), BOISR achieves further accuracy gains, demonstrating the advantage of using this prior over learning the weight from ground-up.

Extending vanilla,
SWAT~\cite{liu2025few} applies a second-stage finetuning using the few-shot real images,
achieving +1.25\% accuracy gains.
Yet, 
this second-stage finetuning marginally improves BOISR only by 0.6\% (see Suppl. \S\ref{sec:more_ablation_study} for details),
showing the benefit of BOISR in learning per-instance weights for synthesized images by maximizing validation accuracy.

Supplementary \S\ref{sec:more_results} provides results under the 8- and 16-shot settings.
The results 
show that, 
(1) BOISR consistently improves over the vanilla by +$\sim$4\%,
(2) the benefit of training over LMM-synthesized images diminishes when more labeled real training images become available.

\subsection{Further Analysis}
\label{ssec:analysis}

{\bf  Synthetic data scale vs. test accuracy.} 
\cref{fig:data_scale} shows that,
finetuning with more BOB-synthesized images exhibits overfitting,
whereas finetuning with more LMM-synthesized images continues to improve the final VSR accuracy.
By learning per-instance weights,
BOISR benefits more from using an increasing number of LMM-synthesized images.
These results demonstrate better training scalability by using LMM-synthesized images and our per-instance weight learning technique.

{\bf Generalization across different synthetic data sources and backbones.}
As shown in \Cref{tab:different_LMMs},
using images synthesized by different LMMs (e.g., Qwen and FLUX.2-klein-9B~\cite{flux-2-2025}) resoundingly outperforms those synthesized by BOB, which trains a species image generator from ground up.
This reconfirms the effectiveness of using off-the-shelf LMMs to synthesize species images to enhance VSR.
Moreover,  \Cref{tab:different_syndata_source} validates the generality of our per-instance weight learning technique over synthetic images generated using different models, by comparing with the results of vanilla finetuning on these data.
Lastly, \Cref{tab:different_FMs} evaluates the generalizability of BOISR across different backbones, including the visual encoder of OpenCLIP~\cite{ilharco2021openclip} and BioCLIP~\cite{stevens2024bioclip}, as well as DINOv3~\cite{simeoni2025dinov3}.

\begin{figure}[t]
    \centering
    \begin{minipage}{0.46\textwidth}
        \includegraphics[width=\linewidth, clip=true,trim = 0mm 0mm 0mm 0mm]{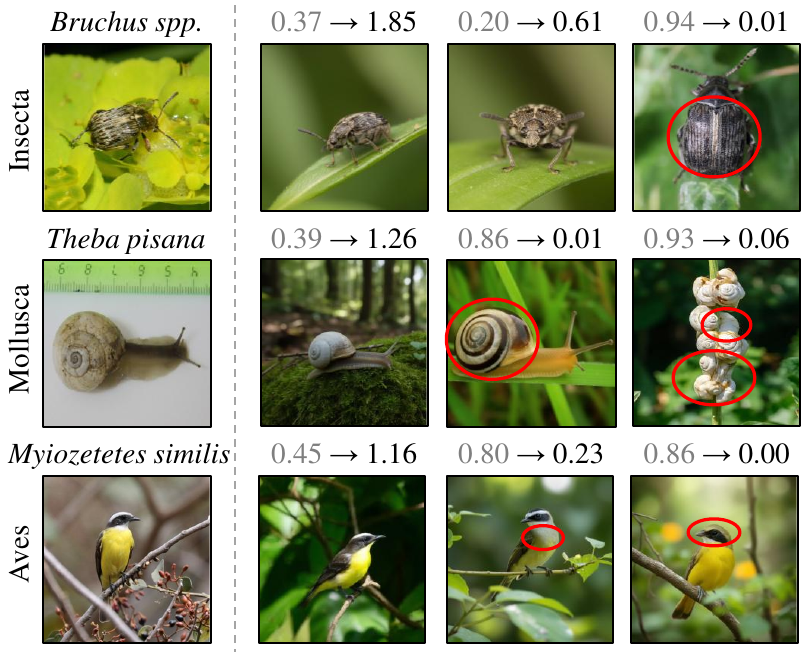}
    \end{minipage}
    \hfill
    \begin{minipage}{0.50\textwidth}
        \caption{
        \textbf{Qualitative results.}
        For three species with reference in the first column, 
        we present LMM-synthesized images with their initialized and learned  weights (Eq.~\ref{eq: final_weight}).
        The red circles on the synthetic images point to identifiable morphological artifacts.
        These examples demonstrate BOISR's ability to downweight morphologically artificial images and upweight ``right'' ones.
        }
    \label{fig:example_weights}
    \end{minipage}
\end{figure}

{\bf Visualization of the per-instance weight learning.}
\cref{fig:example_weights} illustrates how $\delta$ learning adjusts the  weights in Eq.~\ref{eq: final_weight}.
For example, a synthetic sample with relatively low similarity but good visual quality receives a substantially higher weight after $\delta$ learning (e.g., 0.37 $\rightarrow$ 1.85).
In contrast, a sample with high similarity but obvious morphological artifacts is assigned a much lower weight (e.g., 0.94 $\rightarrow$ 0.01).
These examples demonstrate that BOISR can adjust similarity-based weights to better reflect the actual utility of individual synthetic samples for downstream recognition.

\section{Impacts, Limitations, and Future Work}

{\bf Societal impacts.} 
Our study holds positive impacts on advancing species discovery in life sciences.
For example, our simple method helps democratize computational techniques within science communities who may lack computational expertise.
However,
our method could be misused to generate fabricated species images to purposefully mislead scientific discovery.
Moreover, as our method is broadly applicable, it carries potential risks of misuse across other domains involving underrepresented and vulnerable groups beyond biological species.

{\bf Limitations and future work.}
We note several limitations of our work. 
First,
LMMs produce images with limited diversity in the foreground species appearance; future work could explore algorithms to generate more diverse species images, e.g., by effectively exploiting morphological trait descriptions.
Second, our method repurposes the few-shot training images as a validation set; future work could explore using synthetic data for validation.

\section{Conclusion}
We address the data scarcity challenge in few-shot Visual Species Recognition (VSR) by leveraging off-the-shelf Large Multimodal Models (LMMs) to synthesize species-specific images as additional training data.
As the synthesized images often exhibit morphological artifacts which are difficult to inspect, 
we explore algorithms to dynamically learn per-instance weights alongside updating model parameters,
and present our final method, Bi-level Optimization with Image Synthesis and Reweighting (BOISR).
Extensive experiments across six challenging VSR benchmarks demonstrate that BOISR significantly outperforms recent few-shot and synthetic-data augmentation methods.

\section*{Acknowledgments}
The authors appreciate the insightful feedback from Subhransu Maji.
SK gratefully acknowledges support from 
the CK Foundation and the Plato Initiative.
This work is supported by 
the Science and Technology Development Fund of Macau (0058/2025/RIA2, 0067/2024/ITP2), and
the University of Macau (MYRG-CRG2026-00038-FIC, MYRG-GRG2026-00236-FIC, SRG2023-00044-FST).

{
\small
\bibliography{arxiv}
\bibliographystyle{plainnat}
}

\clearpage

{
\begin{center}
\Large
\textbf{Few-Shot Visual Species Recognition with \\ Synthesized Species Images}
(Appendix)
\end{center}
}

\renewcommand{\thesection}{\Alph{section}}
\renewcommand{\theHsection}{\Alph{section}}
\setcounter{section}{0}

The appendix supplements our main paper with more details. 
It is organized as follows: 
\begin{itemize}

 \item {\bf Section \ref{sec:datasets}} describes datasets used in our experiments and visualizes examples of real data.

\item {\bf Section \ref{sec:hyperparams}} details hyperparameters used in our work.

\item {\bf Section \ref{sec:prompts}} presents various prompt templates of LMM synthesis and examples of synthesized images.

\item {\bf Section \ref{sec:more_results}} provides more benchmark results of BOISR, comparing it with other methods under varying shot of labeled data and analyzing its computation cost.

\item {\bf Section \ref{sec:more_ablation_study}} provides more experiments studying the synthesis and learning recipe for BOISR.

\item {\bf Section \ref{sec:code}}  provides code to reproduce our results.

\end{itemize}

{
\setlength{\tabcolsep}{0.9em}
\begin{table}[b]
\centering
\begin{minipage}{0.48\textwidth}
    \scalebox{0.68}{
    \begin{tabular}{lrrrr}
    \toprule 
    dataset & \# class   &  \# original train images & \# test images \\
    \midrule
    Insecta \cite{he2023species196}  & 78 & 2,960 & 2,910 \\
    Weeds \cite{he2023species196} & 20 & 890 & 913 \\
    Mollusca \cite{he2023species196} & 7 & 688 & 704 \\
    PlantDoc \cite{meta-album-2022}  & 27 & 432 & 648 \\
    Fungi \cite{picek2025fungitastic}  & 196 & 61,928 & 3,805 \\
    Aves \cite{semi-aves} & 200 & 5,959 & 4,000 \\
    \bottomrule
    \end{tabular}}
\end{minipage}
\hfill
\begin{minipage}{0.49\textwidth}
    \vspace{3mm}
    \caption{\small \textbf{Details of benchmarks used in our experiments.}
    We list the number of classes (species or taxa at fine-grained level), number of original training images and test images below. 
    Our few-shot setup randomly samples $K$-shot ($K$ = 4, 8, 16) images per class from the original training set and evaluates on the test set.
    }
    \label{tab:datasets}
\end{minipage}
\end{table}
}

\section{Summary of Datasets}
\label{sec:datasets}

\Cref{tab:datasets} summarizes the six VSR benchmarks used in our study. We construct the benchmarks from existing public datasets.
Specifically, we use the 200 species from the Aves subset~\cite{semi-aves} of iNaturalist for the ``Aves'' benchmark~\cite{van2018inaturalist}.
For the ``PlantDoc'' benchmark, we use its 27 taxa in~\cite{meta-album-2022}.
Additionally, we sample data from Species196~\cite{he2023species196} to create three benchmarks:
``Insecta'' (78 taxa), ``Weeds'' (20 taxa), and  ``Mollusca'' (7 taxa). 
Furthermore, we construct the ``Fungi'' benchmark (196 taxa) by sampling data from the FungiTastic-M~\cite{picek2025fungitastic}.
For all these benchmarks, we randomly sample $K$-shot ($K = 4, 8, 16$) labeled data for training, and evaluate on a held-out test set for each benchmarks.
\cref{fig:datasets} provides visual examples from each VSR benchmark.

We collect text descriptions of morphological traits for each species from crowdsourced knowledge platforms, as listed in \Cref{tab:knowledge_source}.
We then condense the collected descriptions using Qwen2.5-VL-7B-Instruct to a maximum of 100 words.  
\S\ref{sec:code} provides instructions to access the images and descriptions in our datasets.

\section{Details of Hyperparameters}
\label{sec:hyperparams}

We provide the detailed models and hyperparameters used for synthesizing images and finetuning our VSR model.

\textbf{Image Synthesis.}
For Test-to-Image (T2I) generation, we use Qwen-Image~\cite{wu2025qwen} and follow its official guidelines to generate image at $1,328 \times 1,328$ resolution with 40 inference steps.
For Image-to-Image (I2I) generation, we use Qwen-Image-Edit-2509~\cite{wu2025qwen} with the same number of inference steps, without explicitly specifying the output resolution.
To compare with recent synthesis methods BOB~\cite {yang2026beyond} and TaxaDiffusion~\cite {monsefi2025taxadiffusion}, we finetune Stable Diffusion v1.5~\cite{rombach2022high} with the $K$-shot training data using their reported hyperparameters, and then synthesize 100 images per species following their respective generation settings.
We provide instructions for reproducing our image synthesis in Section \ref{sec:code}.

\textbf{VSR Model Finetuning.}
For training our VSR model using BOISR, we adapt the Vision-Language Models (VLMs) OpenCLIP \cite{cherti2023reproducible} and BioCLIP \cite{stevens2024bioclip} and Vision Foundation Model (VFM) DINOv3 \cite{simeoni2025dinov3}. 
Following the relaistic validation-free protocol \cite{liu2025few, liu2026solving, clap24}, we direct use the hyperparameters reported in prior work \cite{liu2025few, liu2026solving} and apply the same fixed hyperparameters to all datasets. 
To finetune the VLMs,
we first perform linear probing with the classifier initialized from the text embeddings of the class names, then finetune both the visual encoder and classifier.
For the VFM DINOv3, we randomly initialize its classifier for linear probing.
During training, we adopt two standard data augmentations: RandomResizedCrop and RandomHorizontalFlip, and use the AdamW optimizer~\cite{jiang2021decoupled} with a cosine annealing learning rate schedule and a weight decay of $10^{-2}$.
We set the learning rate to $10^{-6}$ and $10^{-4}$ for the backbone and classifier, respectively.
For the meta-learning rate $\eta$, since no prior work provides a reference for $\eta$, we follow \cite{su2021realistic, liu2026solving} to conduct cross-dataset tuning. Specifically, we tune the meta-learning rate on the Insecta dataset, obtaining a value of 30, and then apply the same value for all other datasets.
We use a batch size of 32 for OpenCLIP and 16 for BioCLIP and DINOv3. 
To facilitate the finetuning of OpenCLIP and BioCLIP, we follow 
\cite{liu2026solving} to use a learnable temperature initialized at 0.07 for cross-entropy loss calculation.
We train for 20 epochs on Weeds, Mollusca, and PlantDoc, and 50 epochs on larger datasets (Insecta, Fungi, and Aves).

For all compared methods, we use the same classifier initialization strategy and adopt the hyperparameters reported in their respective papers \cite{liu2025few, lin2023multimodality, jia2022visual, zanella2024low} .
To note, the validation-free protocol does not allow a validation set for checkpoint selection. Thus, we use the last training checkpoint for all methods and report their test accuracies.

\begin{figure*}[t]
    \centering
    \includegraphics[width=\linewidth]{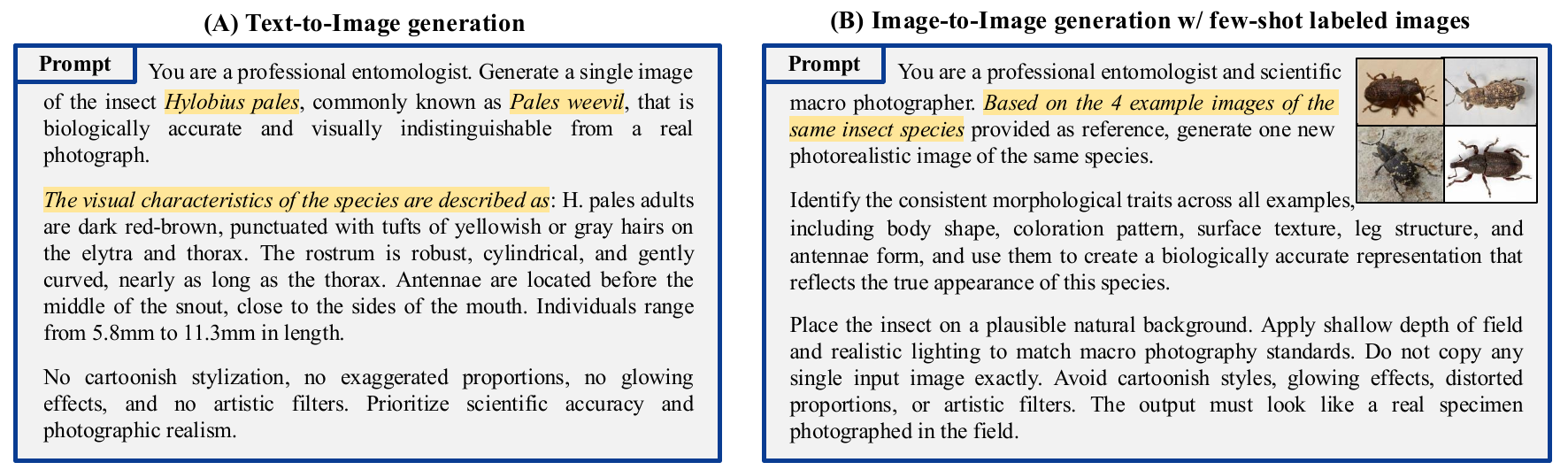}
    \vspace{-7mm}
    \caption{\small
    {\bf Prompt templates in image generation with Large Multimodal Models (LMMs).}
    \textbf{(A)} We prompt LMMs for text-to-image (T2I) generation using both the species' scientific and common names, optionally supplemented with descriptions of its morphological traits. 
    \textbf{(B)} For image-to-image (I2I) generation, we incorporate one (as illustrated in~\cref{fig:prompt_I2I}) or multiple (few-shot) labeled real images as reference into the prompts and instruct the LMM to place the species in a different natural background.
    \cref{fig:ablation_synthesis} compares different prompting strategies and demonstrates that LMMs can readily synthesize high-quality species images to facilitate VSR model training.
    }
    \label{fig:prompt_suppl}
\end{figure*}

{
\setlength{\tabcolsep}{0.8em}
\begin{table}[t]
  \centering
  \caption{\small
  {\bf Knowledge sources for morphological trait descriptions.}
  We collect textual descriptions of morphological traits for each species from publicly available knowledge sources. 
  The table lists the specific sources used for each benchmark.
  }
  \vspace{-2mm}
  \scalebox{0.66}{
    \begin{tabular}{lp{22cm}}
    \toprule
    benchmark & knowledge sources \\
    \midrule
    Insecta & Wikipedia; IDtools; Zenodo; Pacific Northwest Handbooks; Britannica; Picture Insect; Grokipedia; Global Invasive Species Database \\
    Weeds & Wikipedia; World Flora Online; AyurvedaWiki \\
    Mollusca & Wikipedia; Grokipedia; Texas Invasive Species Institute \\
    PlantDoc & Wikipedia; Budburst; UConn Home Garden Education Office; PlantVillage; WVU Extension; Virginia Tech Dendrology; GrowVeg; Britannica; CABI; UW Vegetable Pathology \\
    Fungi & Wikipedia; The genus Mycena of Northern Europe; englishfungi; First Nature; Project Noah; Wild Food UK; Mushroom World; Picture Mushroom; MushroomExpert; Monaco Nature Encyclopedia; NatureSpot \\
    Aves  & Wikipedia; Birds of the World; Oiseaux-Birds \\
    \bottomrule
    \end{tabular}}
  \label{tab:knowledge_source}
\end{table}}

\section{Prompt Templates and Synthesized Images}
\label{sec:prompts}

\begin{figure}[t]
    \centering
    \includegraphics[width=0.72\linewidth]{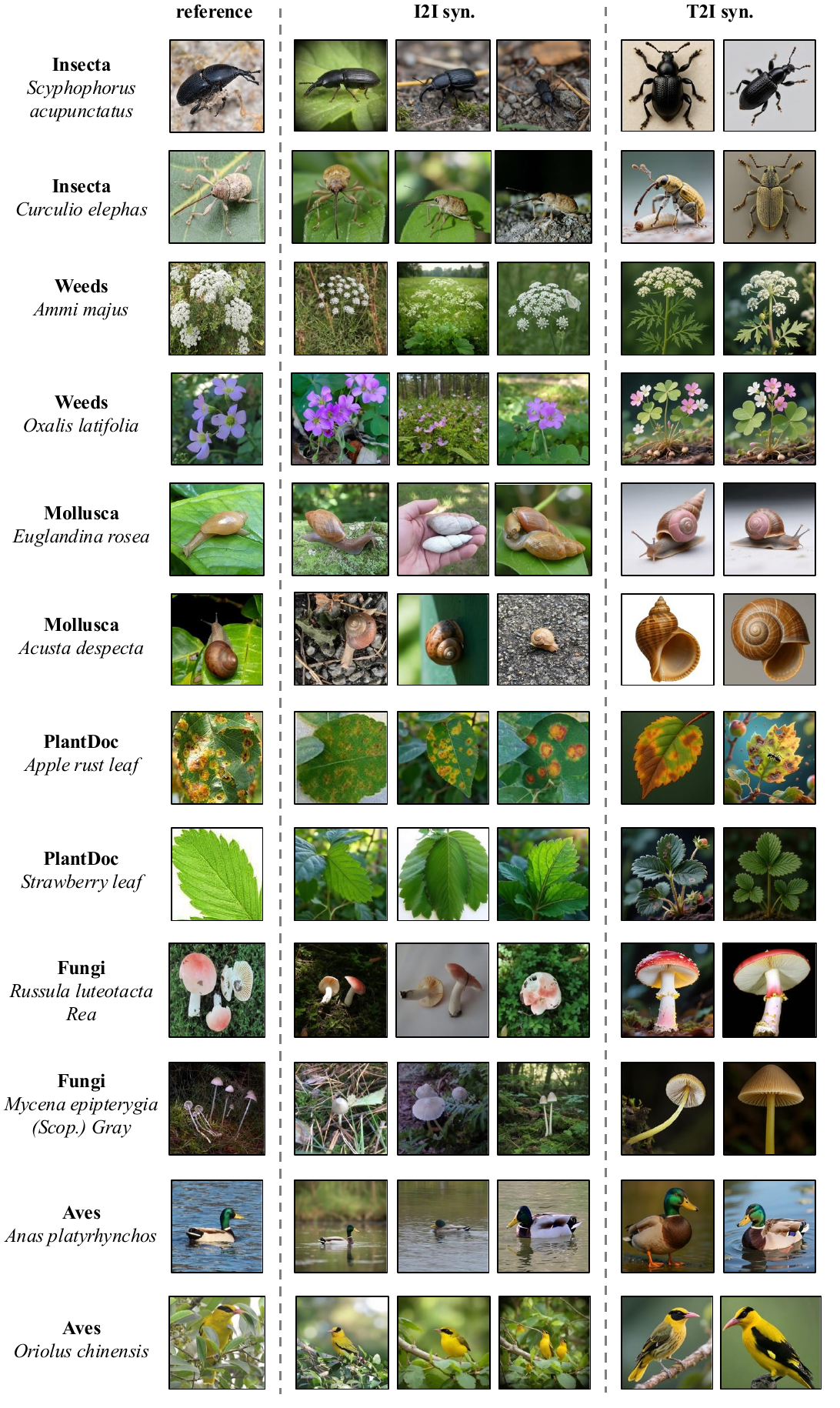}
    \vspace{-3mm}
    \caption{\small
    {\bf Visual comparison of reference and synthetic examples (using Qwen) from the six VSR benchmarks.}
    These benchmarks cover diverse taxonomic groups, including birds, insects, fungi, plants, and mollusks, with substantial variation in species appearance and background environments.
    For each benchmark, we randomly select two species for visualization.
    I2I generally produces higher-quality images than T2I, while the visual diversity of the synthetic images primarily comes from variations in background environments rather than substantial changes in foreground species appearance.
    }
    \label{fig:datasets}
\end{figure}

\Cref{fig:prompt_suppl} supplements the \Cref{fig:prompt_I2I} in the main paper with prompt templates for T2I and I2I image synthesis with LMMs. 
Specifically, \Cref{fig:prompt_I2I} presents the template for I2I generation with a single labeled image, while \Cref{fig:prompt_suppl} presents the templates for T2I generation and I2I generation with multiple labeled images.
\cref{fig:ablation_synthesis} compares the finetuning performance with images generated with these prompting strategies. 
Training with T2I-generated images provides only marginal improvement over the FSFT baseline, whereas I2I-generated images yield substantially larger gains.
The results demonstrats that LMMs readily synthesize high-quality species images to facilitate VSR model training.
We show more synthesized images from each dataset in \cref{fig:datasets}, where I2I-generated synthetic data also exhibit higher visual quality than their T2I counterparts.

{
\setlength{\tabcolsep}{0.5em}
\begin{table}[t]
  \centering
  \begin{minipage}{0.42\textwidth}
      \scalebox{0.65}{
    \begin{tabular}{llrrr}
    \toprule
    syn. methods & venue\&year & \# params. & \makecell{train \\ (hrs)} & \makecell{generation \\ (sec/img)} \\
    \midrule
    TaxaDiffusion~\cite{monsefi2025taxadiffusion} & \textcolor[rgb]{ .502,  .502,  .502}{ICCV'25} & 0.86B & 25    & 2  \\
    BOB~\cite{yang2026beyond} & \textcolor[rgb]{ .502,  .502,  .502}{CVPR'26}  & 0.86B & 4     & 2  \\
    T2I w/ FLUX & \textcolor[rgb]{ .502,  .502,  .502}{ours} & 9B & n/a & 8  \\
    I2I w/ FLUX & \textcolor[rgb]{ .502,  .502,  .502}{ours} & 9B & n/a  & 10  \\
    T2I w/ Qwen & \textcolor[rgb]{ .502,  .502,  .502}{ours} & 20B & n/a  & 37 \\
    I2I w/ Qwen & \textcolor[rgb]{ .502,  .502,  .502}{ours} & 20B & n/a  & 55 \\
    \bottomrule
    \end{tabular}}
  \end{minipage}
  \hfill
  \begin{minipage}{0.56\textwidth}
      \caption{\small
  {\bf Comparison of computation cost for image synthesis.} 
  We compare the computational cost of our LMM-based synthesis with recent methods on Insecta in a 4-shot setting. 
  Unlike prior methods BOB and TaxaDiffusion that require finetuning a task-specific image generation model, our approach incurs zero training costs.
  Due to the much larger size of LMMs, our approach does require longer latency to generate each image than the compared methods. However, using a smaller LMM, such as FLUX, can significantly speed up the generation.
  Moreover, as shown in \Cref{tab:different_LMMs}, both Qwen and FLUX-based synthesis achieve better recognition performance than the compared methods.
  }
  \label{tab:cost_sys}
  \end{minipage}
  \vspace{-2mm}
\end{table}}

\begin{table}[t]
  \centering
  \begin{minipage}{0.46\textwidth}
  \caption{\small
  {\bf Comparison of model training cost.}
  We compare the per-epoch training time of vanilla finetuning and BOISR on Insecta in a 4-shot setting.
  Due to the added cost of bi-level optimization to learn the per-instance weights (cf. \Cref{alg:meta_reweighting}), BOISR incurs approximately $1.5\times$ the per-epoch training time of vanilla finetuning, while boosting mean recognition accuracy by 4\% across six benchmarks.
  }
  \vspace{-3mm}
  {
\setlength{\tabcolsep}{2.1em}
  \scalebox{0.79}{
    \begin{tabular}{lcc}
    \toprule
    methods & time / epoch & mean acc. \\
    \midrule
    vanilla & 28 sec   & 47.28 \\
    BOISR & 41 sec   & 51.28 \\
    \bottomrule
    \end{tabular}}}
  \label{tab:cost_finetuning}
  \end{minipage}
  \hfill
  \begin{minipage}{0.49\textwidth}
  \caption{\small
  {\bf Learning weights for few-shot real data in BOISR provides no additional gains.}
  We further learn weights for the few-shot real data instead of fixing them to 1 (cf. \cref{Eq: weighted_loss}) when training with synthetic data. 
  Learning these weights slightly degrades performance, suggesting that the expert-labeled real data provide reliable supervision and should retain fixed weights as anchors to learn weights for synthetic data.
   }
  \vspace{-3mm}
  {
\setlength{\tabcolsep}{0.59em}
  \scalebox{0.63}{
    \begin{tabular}{cccccccc}
    \toprule
    \makecell{learn weight \\ for FS data?} & Insecta & Weeds & Mollusca & PlantDoc & Fungi & Aves  & \cellcolor{col33}mean \\
    \midrule
    \xmark & 48.28 & 55.22 & 78.20 & 62.93 & 18.27 & 44.75 & \cellcolor{col33}51.28 \\
    \cmark & 48.30 & 55.16 & 77.77 & 60.51 & 18.56 & 44.91 & \cellcolor{col33}50.87 \\
    \bottomrule
    \end{tabular}}}
    \label{tab:BOISR+}
  \end{minipage}
\end{table}

\section{More Benchmarking Results}
\label{sec:more_results}

We provide more benchmarking results with prior FSL and SDA methods under varying $K$ settings and analyze the compute cost of BOISR.

{\bf Benchmarking Results under Different Few-shot Settings.} 
\Cref{tab:complete_benchmark_results} reports the benchmarking results under the 4, 8, and 16-shot settings.
Overall, the gains from synthetic data diminish as more real training data become available. 
Nevertheless, BOISR consistently achieves the best performance across all three settings, highlighting the effectiveness of its per-instance reweighting strategy in exploiting synthetic data. 

{\bf Comparison with Focal Loss.} 
Additionally, we compare BOISR with focal loss \cite{lin2017focal}, which down-weights high-confidence easy samples while emphasizing challenging low-confidence ones. 
Results show that finetuning with focal loss consistently underperforms vanilla finetuning across all few-shot settings.
Considering that low-confidence samples often exhibit lower similarity to the few-shot data, 
the results suggest that increasing the weights for difficult samples might prevent the model from exploiting the synthesized images.
In contrast, stemming from the similarity-based reweighting (cf. \S\ref{ssec:methods_learning}), our BOISR learns to assign higher weights to the more similar synthesized samples, facilitating the exploitation of synthesized images and yielding better performance.

{\bf Computation Cost.}
We evaluate the computational cost of BOISR from two perspectives: image synthesis and downstream model training.
\Cref{tab:cost_sys} compares our LMM-based synthesis approach with two recent SDA methods, BOB \cite{yang2026beyond} and TaxaDiffusion \cite{monsefi2025taxadiffusion}.
Unlike these methods, which require additional finetuning a generative model on task-specific data, our approach incurs no generator training cost by leveraging the off-the-shelf LMMs.
Although LMM-based synthesis requires more computation per generated image, a more efficient LMM, such as FLUX, can substantially reduce the generation cost. 
More importantly, both Qwen- and FLUX-based synthesis achieve stronger recognition performance than these methods (cf. \Cref{tab:different_LMMs}), confirming LMMs readily generate synthesized species images.
We further compare the downstream training cost of vanilla finetuning and BOISR in \Cref{tab:cost_finetuning}.
Due to the bi-level optimization, BOISR requires approximately $1.5\times$ the per-epoch training time of vanilla fine-tuning, but this modest overhead yields a notable average accuracy gain of 4\% across six benchmarks.

\begin{table}[t]
  \centering
  \begin{minipage}{0.46\textwidth}
   \caption{\small
  {\bf Ablation study on I2I generation with a single image.}
  We study three I2I generation strategies by prompting LMMs to change the background, camera view, or camera distance. 
  The three strategies yield different performance gains across benchmarks, while all outperform the FSFT baseline. 
  Therefore, we combine all three strategies for large-scale I2I synthesis.
  }
  \vspace{-3mm}
  {
    \setlength{\tabcolsep}{0.48em}
  \scalebox{0.58}{
    \begin{tabular}{lccccccc}
    \toprule
    \makecell{I2I method\\ w/ single image} & Insecta & Weeds & Mollusca & PlantDoc & Fungi & Aves  & \cellcolor{col33}mean \\
    \midrule
    \rowcolor{lightgrey}FSFT~\cite{liu2025few}  & 43.20 & 69.77 & 55.82 & 42.59 & 13.93 & 47.23 & \cellcolor{col33}45.42 \\
    \midrule
    background & \textbf{47.94} & 72.40 & 54.97 & \textbf{44.75} & 15.80 & \textbf{48.38} & \cellcolor{col33}47.37 \\
    camera view & 46.94 & \textbf{73.49} & 54.83 & 43.83 & \textbf{15.85} & 48.08 & \cellcolor{col33}47.17 \\
    distance & 47.66 & 72.84 & \textbf{56.68} & 43.98 & 15.43 & 48.30 & \cellcolor{col33}\textbf{47.48} \\
    \bottomrule
    \end{tabular}}}
  \label{tab:I2I_synthesis_abl}
  \end{minipage}
  \hfill
  \begin{minipage}{0.5\textwidth}
      \caption{\small
      {\bf Extra gains by Stage-2 finetuning on few-shot real data.}
      Starting from the stage-1 model trained with both few-shot and synthetic data with reweighting, we further finetune on few-shot real data only. 
      This brings 0.62\% gains for BOISR, compared with the 1.25\% gains for SWAT~\cite{liu2025few}.
      The results show that the per-instance reweighting in BOISR enables more effective utilization of synthetic data, making the Stage-2 finetuning less crucial.
    }
  \vspace{-3mm}
  {
    \setlength{\tabcolsep}{0.4em}
  \scalebox{0.64}{
    \begin{tabular}{llccccccl}
    \toprule
    & methods & Insecta & Weeds & Mollusca & PlantDoc & Fungi & Aves  & \cellcolor{col33}mean \\
    \midrule
    \multirow{2}[1]{*}{\rotatebox{90}{\scriptsize{SWAT}}} & vanilla & 50.00  & 73.82  & 57.39  & 42.13  & 16.19  & 44.13  & \cellcolor{col33}47.28  \\
    & \quad + stage-2  & 51.37  & 75.14  & 58.81  & 41.82  & 17.37  & 46.65  & \cellcolor{col33}48.53 \gain{1.25}  \\
    \midrule
    \multirow{2}[1]{*}{\rotatebox{90}{\scriptsize{BOISR}}} & reweighting & 47.73 & 54.40 & 76.56 & 62.78 & 17.90 & 44.60 & \cellcolor{col33}50.66 \\
    & \quad + stage-2 & 48.28 & 55.22 & 78.20 & 62.93 & 18.27 & 44.75 & \cellcolor{col33}51.28 \gain{0.62} \\
    \bottomrule
    \end{tabular}}}
    \label{tab:BOISR_stage2}
  \end{minipage}
\end{table}

\section{Further Experiments.}
\label{sec:more_ablation_study}
We provide additional experiments on the I2I synthesis strategies, settings of per-instance weights learning, and stage-wise training to verify the design of BOISR.

{\bf I2I Synthesis Strategies.}
We investigate three I2I synthesis strategies by prompting the LMM to modify the background, camera view, or camera distance of a single image, respectively. 
As reported in \Cref{tab:I2I_synthesis_abl}, the three strategies yield different gains across benchmarks, with none consistently outperforming the others. Nevertheless, all three remarkably improve over the FSFT baseline. 
We therefore adopt all three strategies for large-scale I2I synthesis.

{\bf Learning weights for few-shot real data provides no additional gains.} 
We investigate whether further learning the per-instance weight for few-shot real data can improve BOISR. 
Results in \Cref{tab:BOISR+} shows that doing so slightly degrades performance. 
This suggests that expert-labeled real data already provide reliable supervision and they are better to be kept at fixed weights to serve as anchors to learn the weights for synthetic data.

{\bf BOISR effectively exploits synthetic data through reweighting.} 
\Cref{tab:BOISR_stage2} shows that 
further finetuning the stage-1 model trained with our reweighting strategy using only few-shot real data yields a small gain of 0.62\%, compared with the larger gain of 1.25\% from the same stage-2 finetuning applied to vanilla finetuning (cf. SWAT~\cite{liu2025few}). 
The limited gain in stage-2 suggests that BOISR has effectively exploited synthetic data in stage 1 training than vanilla finetuning.

\begin{figure}[t]
    \centering
    \begin{minipage}{0.48\textwidth}
        \includegraphics[width=\linewidth]{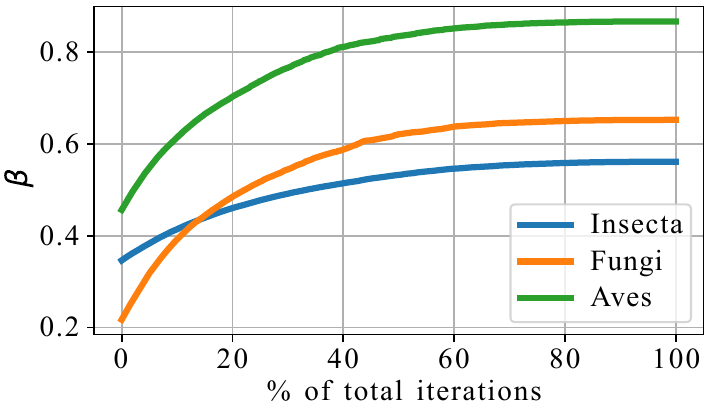}
    \end{minipage}
    \hfill
    \begin{minipage}{0.48\textwidth}
    \caption{small
    {\bf Training curves of $\beta$.}
    We train BOISR for 50 epochs on Insecta, Fungi, and Aves, 
    recording $\beta$ every 100 iterations and plotting the trajectories against the percentage of total training iterations. 
    With a small learning rate and a decay schedule, $\beta$ avoids trivial collapse and increases smoothly and converges steadily across all three datasets.
    }
    \label{fig:beta_curve}
    \end{minipage}
\end{figure}

{\bf Bias term $\beta$ remains stable during training.} 
We empirically verify that using a small learning rate with a decay schedule prevents the trivial collapse of the bias term $\beta$ in practice. 
As shown in \Cref{fig:beta_curve}, $\beta$ increases smoothly and converges steadily across training rather than diverging toward infinity.

\section{Open-Source Code}
\label{sec:code}

We include our code in the supplementary material, comprising the following components.

{\bf Requirements.} Running the code requires Python, PyTorch, and other common packages. We list all dependencies in the \textit{requirements.txt} file for convenient installation. Additionally, we include detailed environment setup instructions in the \textit{README.md} file. We used Python 3.12.12 and PyTorch 2.9.1 for experiments.

{\bf License.} We will release our code under the MIT license.

{\bf Instructions.} 
We provide detailed instructions for reproducing our experiments in the following markdown files:
\begin{itemize}
    \item \textit{DATASETS.md} provides detailed steps for installing the datasets used in our experiments.
    \item \textit{README.md} provides detailed guidelines on how to set up the environment and run the demo of the proposed methods.
\end{itemize}

{\bf Demo.} The code includes two demos to demonstrate our BOISR, including LMM-based species image generation and per-instance reweighting.
The details of the demos are as follows:
\begin{itemize}
    \item \textit{FLUX\_synthesis\_demo.ipynb} contains the implementation of species image generation via T2I and I2I using FLUX.2-klein-9B.
    \item \textit{BOISR\_demo.ipynb} contains the implementation of per-instance reweighting using OpenCLIP ViT-B/32 under the 4-shot setting on the Insecta benchmark. 
\end{itemize}

{
\setlength{\tabcolsep}{0.82em}
\begin{table*}[t]
  \centering
  \caption{\small
  {\bf Benchmarking results} under 4-, 8- and 16-shot settings.
  All the compared methods adapt the visual encoder of OpenCLIP ViT-B/32~\cite{ilharco2021openclip}.
  As more labeled real images become available, training on synthetic data from BOB~\cite{yang2026beyond}, the most recent SDA approach that relies on a generative model finetuned on few-shot real data, can outperform the FSFT baseline~\cite{liu2025few}.
  However, the gains of training over synthetic data by either BOB or our LMM-based synthesis, diminishes with increasing amount of real training data.
  Nevertheless, BOISR consistently improves over the vanilla finetuning by $\sim$4\% and achieves the best performance across all few-shot settings.
  }
  \vspace{-3mm}
  \scalebox{0.76}{
    \begin{tabular}{cc@{\hspace{1.5em}}c@{\hspace{1em}}llrrrrrrr}
    \toprule
          &       &     & methods & venue\&year & Insecta & Weeds & Mollusca & PlantDoc & Fungi & Aves  & \cellcolor{col33}mean \\
    \midrule
    \multirow{14}[6]{*}{4 shot} & \multirow{4}[2]{*}{FSL} &       & Linear probing & \textcolor[rgb]{ .502,  .502,  .502}{ICML'21} & 27.46 & 57.28 & 37.93 & 34.11 & 8.88  & 44.83 & \cellcolor{col33}35.08 \\
          &       &       & FSFT  & \textcolor[rgb]{ .502,  .502,  .502}{CVPR'25} & 43.20 & 69.77 & 55.82 & 42.59 & 13.93 & 47.23 & \cellcolor{col33}45.42 \\
          &       &       & VPT-shallow & \textcolor[rgb]{ .502,  .502,  .502}{ECCV'22} & 42.58 & 66.05 & 53.55 & 40.59 & 12.04 & 43.08 & \cellcolor{col33}42.98 \\
          &       &       & LoRA  & \textcolor[rgb]{ .502,  .502,  .502}{ICLR'22} & 42.96 & 66.48 & 55.54 & 40.28 & 10.46 & 42.58 & \cellcolor{col33}43.05 \\
\cmidrule{2-12}          & \multirow{10}[4]{*}{SDA} &       & TaxaDiffusion & \textcolor[rgb]{ .502,  .502,  .502}{ICCV'25} & 42.41 & 62.98 & 35.65 & 32.25    & 14.74 & 32.58 & \cellcolor{col33}36.77 \\
          &       &       & BOB   & \textcolor[rgb]{ .502,  .502,  .502}{CVPR'26} & 51.99 & 70.76 & 58.81 & 33.95 & 15.22 & 36.30 & \cellcolor{col33}44.51 \\
\cmidrule{3-12}          &       & \multirow{7}[2]{*}{\rotatebox{90}{LMM-synthesis}} & vanilla & \textcolor[rgb]{ .502,  .502,  .502}{our basline} & 50.00 & 73.82 & 57.39 & 42.13 & 16.19 & 44.13 & \cellcolor{col33}47.28 \\
          &       &       & IWAN  & \textcolor[rgb]{ .502,  .502,  .502}{CVPR'18} & 47.01 & 70.43 & 58.52 & 40.43 & 14.72 & 36.95 & \cellcolor{col33}44.68 \\
            &       &       & reweighting via disc. & \textcolor[rgb]{ .502,  .502,  .502}{CVPR'18} & 51.51 & 73.38 & 56.53 & 44.29 & 17.48 & 43.30 & \cellcolor{col33}47.75 \\
          &       &       & SWAT  & \textcolor[rgb]{ .502,  .502,  .502}{CVPR'25} & 51.37 & 75.14 & 58.81 & 41.82 & \underline{17.37} & \underline{46.65} & \cellcolor{col33}48.53 \\
            &       &       & ft w/ focal loss & \textcolor[rgb]{ .502,  .502,  .502}{ICCV'17} & 49.79 & 73.50 & 56.96 & 41.05 & 15.77 & 43.95 & \cellcolor{col33}46.84 \\
            &       &       & L2R   & \textcolor[rgb]{ .502,  .502,  .502}{ICML'18} & \underline{52.82} & \underline{75.36} & \underline{61.36} & \textbf{46.76} & 16.40 & 44.98 & \cellcolor{col33}\underline{49.61} \\
          &       &       & \textbf{BOISR} & \textcolor[rgb]{ .502,  .502,  .502}{\textbf{our final}} & \textbf{55.22} & \textbf{78.20} & \textbf{62.93} & \underline{44.75} & \textbf{18.27} & \textbf{48.28} & \cellcolor{col33}\textbf{51.28} \\

    \midrule

    \multirow{14}[6]{*}{8 shot} & \multirow{4}[2]{*}{FSL} &       & Linear probing & \textcolor[rgb]{ .502,  .502,  .502}{ICML'21} & 42.20 & 59.37 & 47.59 & 39.97 & 13.59 & 50.10 & \cellcolor{col33}42.14 \\
          &       &       & FSFT  & \textcolor[rgb]{ .502,  .502,  .502}{CVPR'25} & 59.31 & 76.78 & 61.79 & 49.69 & 21.92 & \underline{51.93} & \cellcolor{col33}53.57 \\
          &       &       & VPT-shallow & \textcolor[rgb]{ .502,  .502,  .502}{ECCV'22} & 56.29 & 73.17 & 59.80 & 48.92 & 17.85 & 48.73 & \cellcolor{col33}50.79 \\
          &       &       & LoRA  & \textcolor[rgb]{ .502,  .502,  .502}{ICLR'22} & 55.19 & 72.40 & 59.66 & 47.22 & 16.01 & 48.73 & \cellcolor{col33}49.87 \\
\cmidrule{2-12}          & \multirow{10}[4]{*}{SDA} &       & TaxaDiffusion & \textcolor[rgb]{ .502,  .502,  .502}{ICCV'25} & 58.45 & 70.10 & 57.53 &  41.20  & 20.08 & 43.35 & \cellcolor{col33}48.45 \\
          &       &       & BOB   & \textcolor[rgb]{ .502,  .502,  .502}{CVPR'26} & \underline{62.68} & 78.20 & \textbf{68.18} & 46.45 & \underline{24.23} & 46.65 & \cellcolor{col33}54.40 \\
\cmidrule{3-12}          &       & \multirow{7}[2]{*}{\rotatebox{90}{LMM-synthesis}} & vanilla & \textcolor[rgb]{ .502,  .502,  .502}{our basline} & 57.73 & 76.12 & 60.80 & 49.85 & 22.44 & 49.68 & \cellcolor{col33}52.77 \\
          &       &       & IWAN  & \textcolor[rgb]{ .502,  .502,  .502}{CVPR'18} & 55.19 & 76.56 & 63.07 & 47.69 & 21.63 & 43.65 & \cellcolor{col33}51.30 \\
          &       &       & reweighting via disc. & \textcolor[rgb]{ .502,  .502,  .502}{CVPR'18} & 61.10 & 78.09 & \underline{66.62} & 49.23 & 21.71 & 46.95 & \cellcolor{col33}53.95 \\
          &       &       & SWAT  & \textcolor[rgb]{ .502,  .502,  .502}{CVPR'25} & 60.03 & 78.53 & 61.51 & 49.54 & 23.92 & 51.88 & \cellcolor{col33}54.24 \\
          &       &       & ft w/ focal loss & \textcolor[rgb]{ .502,  .502,  .502}{ICCV'17} & 57.70 & 75.58 & 60.51 & 49.69 & 21.89 & 49.20 & \cellcolor{col33}52.43 \\
          &       &       & L2R   & \textcolor[rgb]{ .502,  .502,  .502}{ICML'18} & 60.10 & \underline{79.74} & 66.48 & \textbf{53.09} & 23.68 & 49.55 & \cellcolor{col33}\underline{55.44} \\
          &       &       & \textbf{BOISR} & \textcolor[rgb]{ .502,  .502,  .502}{\textbf{our final}} & \textbf{63.54} & \textbf{80.61} & 65.77 & \underline{50.77} & \textbf{25.86} & \textbf{53.43} & \cellcolor{col33}\textbf{56.66} \\

    \midrule

    \multirow{14}[6]{*}{16 shot} & \multirow{4}[2]{*}{FSL} &       & Linear probing & \textcolor[rgb]{ .502,  .502,  .502}{ICML'21} & 54.71 & 69.88 & 60.94 & 48.77 & 19.63 & 54.15 & \cellcolor{col33}51.35 \\
          &       &       & FSFT  & \textcolor[rgb]{ .502,  .502,  .502}{CVPR'25} & 66.56 & 82.80 & 67.47 & 57.41 & 30.38 & \underline{57.23} & \cellcolor{col33}60.31 \\
          &       &       & VPT-shallow & \textcolor[rgb]{ .502,  .502,  .502}{ECCV'22} & 65.02 & 79.30 & 67.76 & 56.02 & 25.70 & 52.98 & \cellcolor{col33}57.80 \\
          &       &       & LoRA  & \textcolor[rgb]{ .502,  .502,  .502}{ICLR'22} & 62.23 & 79.41 & 67.61 & 52.01 & 23.31 & 53.75 & \cellcolor{col33}56.39 \\
\cmidrule{2-12}          & \multirow{10}[4]{*}{SDA} &       & TaxaDiffusion & \textcolor[rgb]{ .502,  .502,  .502}{ICCV'25} & 65.95 & 57.94 & 46.88 & 52.78  & 27.31 & 53.70 & \cellcolor{col33}50.76 \\
          &       &       & BOB   & \textcolor[rgb]{ .502,  .502,  .502}{CVPR'26} & \textbf{70.83} & 80.94 & \textbf{72.87} & 53.70 & 29.70 & 54.48 & \cellcolor{col33}\underline{60.42} \\
\cmidrule{3-12}          &       & \multirow{7}[2]{*}{\rotatebox{90}{LMM-synthesis}} & vanilla & \textcolor[rgb]{ .502,  .502,  .502}{our basline} & 63.40 & 79.85 & 64.92 & 57.41 & 27.88 & 52.35 & \cellcolor{col33}57.64 \\
          &       &       & IWAN  & \textcolor[rgb]{ .502,  .502,  .502}{CVPR'18} & 61.86 & 81.49 & 66.19 & 51.08 & 28.49 & 49.30 & \cellcolor{col33}56.40 \\
          &       &       & reweighting via disc. & \textcolor[rgb]{ .502,  .502,  .502}{CVPR'18} & 67.46 & 82.69 & 67.76 & 55.86 & 30.57 & 51.90 & \cellcolor{col33}59.37 \\
          &       &       & SWAT  & \textcolor[rgb]{ .502,  .502,  .502}{CVPR'25} & 66.12 & 82.15 & 67.61 & 56.48 & 30.41 & 55.43 & \cellcolor{col33}59.70 \\
          &       &       & ft w/ focal loss & \textcolor[rgb]{ .502,  .502,  .502}{ICCV'17} & 62.78 & 80.61 & 63.92 & 56.33 &  29.25  &  54.03    &  \cellcolor{col33}57.82\\
          &       &       & L2R   & \textcolor[rgb]{ .502,  .502,  .502}{ICML'18} & 66.36 & \underline{83.57} & 69.89 & \underline{58.64} & \underline{30.62} & 52.83 & \cellcolor{col33}60.32 \\
          &     &     & \textbf{BOISR} & \textcolor[rgb]{ .502,  .502,  .502}{\textbf{our final}} & \underline{68.90} & \textbf{84.45} & \underline{70.46} & \textbf{58.80} & \textbf{33.35} & \textbf{58.20} & \cellcolor{col33}\textbf{62.36} \\
    \bottomrule
    \end{tabular}}
  \label{tab:complete_benchmark_results}
\end{table*}}

\end{document}